\documentclass[10pt,twocolumn,letterpaper]{article}
\usepackage[T1]{fontenc}
\usepackage[pagenumbers]{cvpr}
\usepackage{graphicx}
\usepackage{amsmath,amssymb}
\usepackage{booktabs}
\usepackage{algorithm}
\usepackage{algpseudocode}

\usepackage{tabularx,stfloats,multicol}
\ifdefined\pdfminorversion\pdfminorversion=7\else\fi
\definecolor{cvprblue}{rgb}{0.21,0.49,0.74}
\usepackage[breaklinks,colorlinks,allcolors=cvprblue]{hyperref}
\hypersetup{
  pdftitle={PhysGuide: Steering Robotic Actions through Active Physical Perception},
  pdfauthor={Xiyu Zhu, Yunfan Lou, Boxian Yao, Weile Li, Zinuo Jin, Xuan Han, Zhibo Pang}
}
\makeatletter
\patchcmd{\@maketitle}{\vspace*{24pt}}{\vspace*{14pt}}{}{}
\patchcmd{\@maketitle}{\vspace*{12pt}}{\vspace*{6pt}}{}{}
\makeatother
\title{PhysGuide: Steering Robotic Actions through Active Physical Perception}

\author{%
  Xiyu Zhu\textsuperscript{1,*}\enspace
  Yunfan Lou\textsuperscript{2,*}\enspace
  Boxian Yao\textsuperscript{1,*}\enspace
  Weile Li\textsuperscript{3,4}\enspace
  Zinuo Jin\textsuperscript{1}\enspace
  Xuan Han\textsuperscript{1}\enspace
  Zhibo Pang\textsuperscript{1,\ensuremath{\dagger}}\\[3pt]
  {\small \textsuperscript{1}Peking University\quad
  \textsuperscript{2}National University of Singapore}\\
  {\small \textsuperscript{3}ShanghaiTech University\quad
  \textsuperscript{4}Institute of AI for Industries}\\[2pt]
  {\small
    \textbf{Project page}\enspace
    \href{https://physguide.github.io/}{https://physguide.github.io}%
  }
}

\newcolumntype{Y}{>{\raggedright\arraybackslash}X}
\newcolumntype{L}[1]{>{\raggedright\arraybackslash}p{#1}}

\newsavebox{\columnTableBox}
\newcommand{\insertcolumntable}{%
  \par\addvspace{7pt}{\ifdefined\nolinenumbers\nolinenumbers\fi
  \noindent\usebox{\columnTableBox}\par}}

\newenvironment{suppcolumns}
  {\begin{multicols}{2}\raggedcolumns\ifdefined\leftlinenumbers\leftlinenumbers\fi}
  {\par\end{multicols}}
\newcommand{\nextsuppcolumn}{\par\columnbreak\ifdefined\rightlinenumbers\rightlinenumbers\fi}
\newenvironment{suppdisplay}[1][\intextsep]
  {\par\addvspace{#1}\ifdefined\nolinenumbers\nolinenumbers\fi
   \noindent\begin{minipage}{\linewidth}\centering\captionsetup{hypcap=false}}
  {\end{minipage}\par\addvspace{\intextsep}}

\begin{document}
\maketitle
\begingroup
  \renewcommand{\thefootnote}{\fnsymbol{footnote}}
  \footnotetext[1]{Equal contribution.}
  \footnotetext[2]{Corresponding author.
    \href{mailto:zhibo.pang@pku.edu.cn}{\texttt{zhibo.pang@pku.edu.cn}}}
\endgroup
\begin{abstract}
Vision-language-action (VLA) models and world-action models (WAMs) enable versatile manipulation, yet tasks sensitive to physical properties require quantitative information that visual and tactile observations do not directly specify. Large language model (LLM) agents possess physical priors and reasoning capabilities, but need task-relevant property estimates to apply them effectively. Inspired by human exploratory actions, we develop an active physical perception approach that couples controlled visuo-tactile interactions with a shared global Transformer estimator, achieving 98.00\% tolerance-based validation accuracy. We present PhysGuide, an agent framework whose harness connects an LLM agent, active perception tools, this estimator, and a shared robot executor. The agent invokes active perception tools, uses the resulting property estimates to select actions, and updates its decisions from execution feedback. We also introduce PhysVarBench to assess different policy paradigms on manipulation tasks with individual and coupled physical dependencies. Its eight simulation tasks support training and evaluation of agent, VLA, and WAM policies, with property-labeled interaction data and synchronized manipulation demonstrations. PhysGuide achieves 68.00\% average success on PhysVarBench, outperforming the strongest VLA/WAM baseline by 47.63 percentage points, and achieves 51.25\% average success across four real-world tasks, exceeding the strongest baseline by 38.75 percentage points.

\end{abstract}   
\begin{figure}[t]
    \centering
    \includegraphics[width=\linewidth]{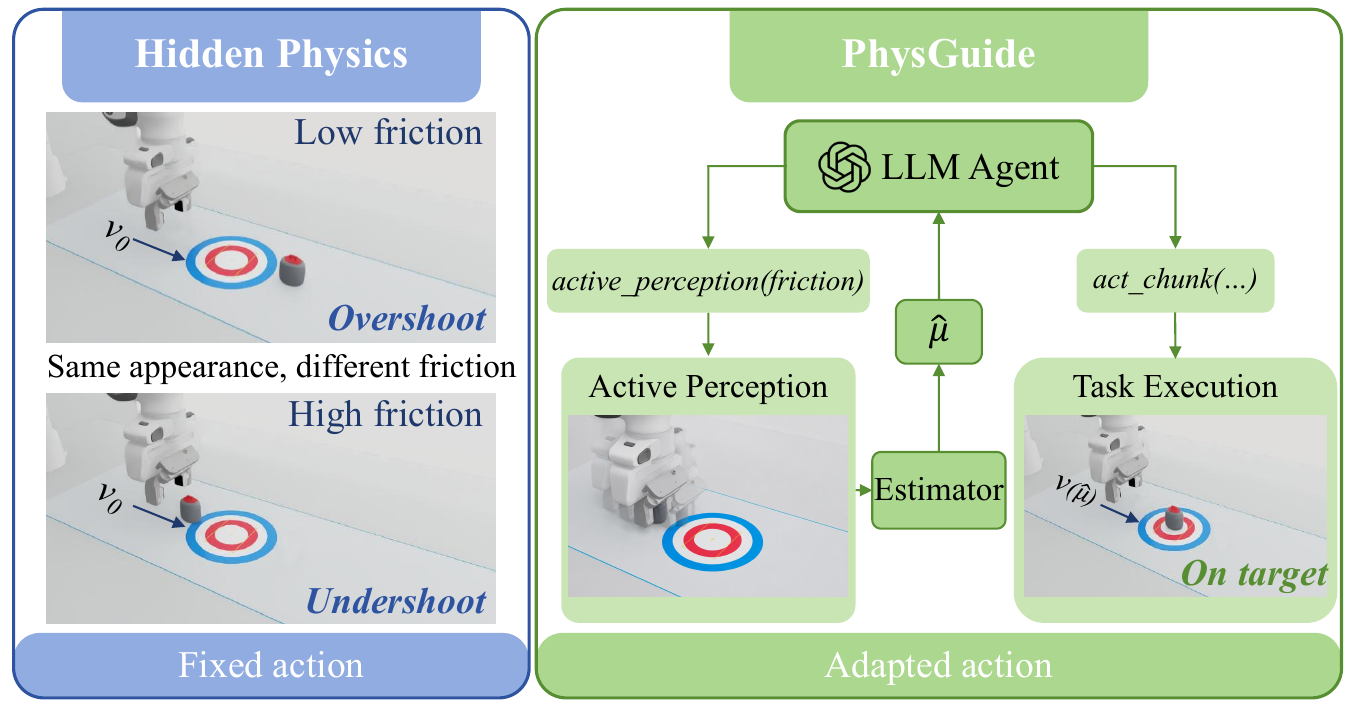}
    \caption{
        Overview of PhysGuide.
        Visually similar scenes with different physical properties can produce
        different outcomes under the same action.
        PhysGuide actively interacts with the environment, estimates physical
        properties from visuo-tactile observations, and uses these
        estimates to guide subsequent manipulation.
    }
    \label{fig:teaser}
\end{figure}
\section{Introduction}

Recent advances in VLA models and WAMs have enabled increasingly versatile robotic manipulation~\cite{openvla,pi05,fastwam}. Visuo-tactile variants extend these capabilities by incorporating contact feedback into policy learning~\cite{n0vtla,n0twam}. However, many manipulation tasks require decisions that depend sensitively on physical properties. For example, choosing a release velocity to reach a target depends on surface friction, while selecting a stable placement depends on the object's center of mass. Visual appearance can leave these properties ambiguous, and tactile responses depend jointly on object properties, applied forces, and contact geometry~\cite{gelsight}. Providing visual and tactile inputs alone therefore does not ensure the precise physical information needed for reliable action selection. This raises a central question: how can robots actively acquire task-relevant physical information and use it to guide manipulation?

We draw inspiration from the exploratory actions people use to understand unfamiliar objects: lifting them to gauge their weight, gently shaking them to feel how they respond, or rubbing their surfaces to assess friction. Our active physical perception approach couples controlled visuo-tactile interactions~\cite{interactive} with quantitative property estimation. A shared global Transformer integrates visual appearance and motion, tactile images, and marker dynamics from these interactions to estimate friction, mass, center-of-mass offset, rotational inertia, and Young's modulus. It supports both single-property tasks and paired sensing sequences for tasks with multiple unknown properties. Across the eight tasks, it achieves 98.00\% validation accuracy within a tolerance of 2\% of each property's design-domain span, providing quantitative physical information for subsequent manipulation.

Building on this process, we introduce PhysGuide (Fig.~\ref{fig:teaser}), an agent framework that integrates active perception, property estimation, and closed-loop manipulation. We use an LLM agent as the main policy because its reasoning and numerical computation capabilities allow it to translate property estimates into task-specific action parameters~\cite{codepolicies,voxposer}. The harness supplies task instructions, physical priors, calibration, and synchronized visual, tactile, and proprioceptive observations. The agent invokes active perception tools to collect interaction sequences and calls the shared estimator to obtain quantitative physical properties. It then combines these estimates with the task goal and current observations to select robot actions. A shared executor carries out the commands and returns updated observations and execution feedback, allowing the agent to revise its decisions in a closed loop.

To assess how different policy paradigms handle manipulation tasks whose success depends critically on physical properties, we introduce PhysVarBench. The benchmark comprises eight simulation tasks spanning five property families, with both individual and coupled physical dependencies. By varying material and inertial parameters under controlled task geometry, it evaluates whether policies adapt their actions to the physical requirements of each interaction. PhysVarBench supports training and evaluation of agent, VLA, and WAM policies, with property-labeled interaction sequences and synchronized manipulation demonstrations. PhysGuide achieves 68.00\% average success on PhysVarBench, exceeding the strongest VLA/WAM baseline by 47.63 percentage points. Across four real-world tasks, it achieves 51.25\% average success, exceeding the strongest baseline by 38.75 percentage points.

Our contributions are threefold:
\begin{itemize}
    \item We introduce an \textbf{active physical perception approach} that estimates five physical properties from controlled visuo-tactile interactions across tasks with individual and coupled physical dependencies, achieving 98.00\% tolerance-based validation accuracy.

    \item We present \textbf{PhysGuide}, an LLM agent framework that uses physical-property estimates acquired through active interaction to steer action selection and closed-loop manipulation.

    \item We introduce \textbf{PhysVarBench}, an eight-task simulation benchmark with property-labeled interaction data and synchronized manipulation demonstrations for training and evaluating agent, VLA, and WAM policies, on which PhysGuide outperforms the strongest VLA/WAM baseline by 47.63 percentage points.
\end{itemize}

\section{Related Work}
\label{sec:related_work}

\subsection{Physical Property Estimation}

Physical properties have been inferred from visual appearance and dynamics~\cite{galileo2015,physics101,image2mass2017} and through visual--tactile associations~\cite{lookfeel2017,teachingfeel2020}. Interactive perception uses exploratory actions to reveal latent properties~\cite{interactive}, supported by tactile sensing and interaction datasets~\cite{gelsight,tactileglove2019,omnipush2019} and tactile simulators~\cite{difftactile,tacex,univtac}. Recent tactile-vision-language models incorporate semantic priors for property reasoning~\cite{octopi,tactilevlm2025}. ViTacPhys~\cite{vitacphys} estimates discrete mass and friction classes alongside continuous stiffness from human visual--tactile demonstrations to condition adaptive grasping. PhysGuide uses agent-invoked sensing interactions and a shared estimator to recover five continuous material and inertial properties from spatiotemporal visuo-tactile observations. These estimates support an LLM agent's quantitative reasoning and closed-loop action selection in tasks with individual and coupled physical dependencies.

\subsection{Agentic Policies for Robotic Manipulation}

Language-mediated robot policies connect high-level reasoning to execution through semantic skill interfaces or programmatic and geometric action representations. Semantic interfaces support task planning, skill selection, and feedback-driven execution~\cite{saycan,innermonologue,palme,socratic,okrobot,rth,showharness}. Other approaches express reasoning as executable programs~\cite{codepolicies,progprompt} or optimize 3D value maps and relational keypoint constraints~\cite{voxposer,rekep}. These interfaces often leave task-specific physical properties implicit. PhysGuide couples interactive property estimation with analytical physical reasoning. The agent invokes active perception tools, obtains continuous property estimates from a shared estimator, and applies physical relations to compute action parameters, such as release velocities and placement positions. The harness executes the resulting commands and returns feedback for subsequent decisions.

\subsection{Foundation Policies and Benchmarks for Robotic Manipulation}
VLA models learn general-purpose manipulation policies from multimodal demonstrations~\cite{rt1,rt2,rtx,octo,openvla,pi0,pi05,grootn1}, while WAMs combine action learning with future-observation modeling~\cite{dreamzero,fastwam}. Their visuo-tactile extensions further incorporate contact information~\cite{n0vtla,n0twam}. TacInno~\cite{tacinno} uses a vision- and action-conditioned tokenizer to encode future tactile changes and trains a VLA policy to predict the resulting tactile innovation codes. Dream-Tac~\cite{dreamtac} uses contact-gated visuo-tactile fusion to jointly model future visual and tactile observations and robot actions.

Manipulation benchmarks provide standardized tasks for multitask learning, language-conditioned control, and knowledge transfer~\cite{metaworld2020,rlbench2020,robosuite2020,calvin2022,libero}. Other suites emphasize generalization across objects, scenes, and environmental perturbations~\cite{maniskill2,arnold2023,colosseum2024}. PhysVarBench focuses on whether policies can acquire and use task-relevant physical information under controlled property variation. It spans five material and inertial properties across eight tasks with individual and coupled dependencies, supporting training and evaluation of agent, VLA, and WAM policies through property-labeled interaction data and synchronized manipulation demonstrations.
\begin{figure*}[t]
    \centering
    \includegraphics[width=\linewidth]{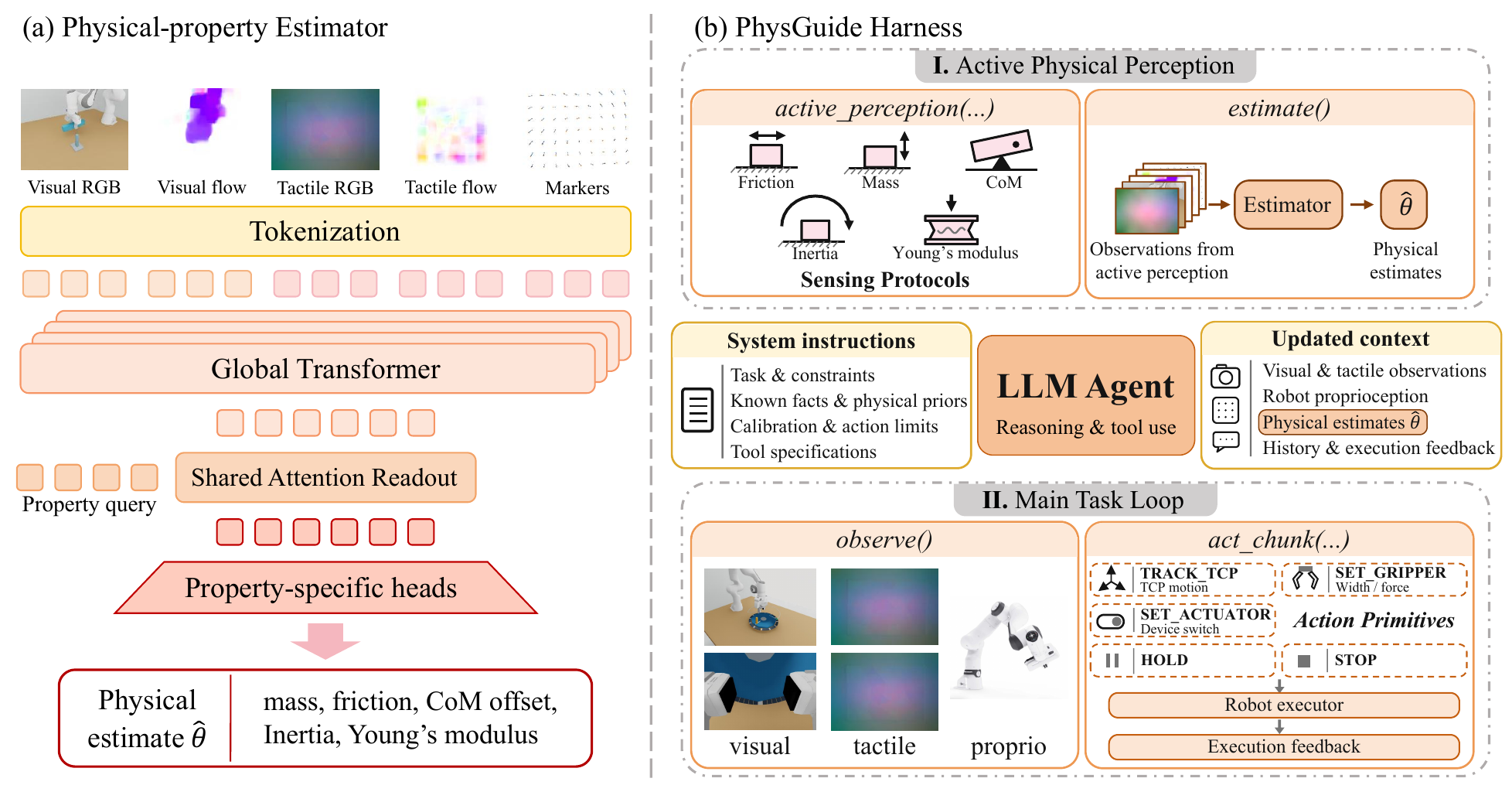}
   \caption{
        \textbf{(a) Physical-property estimator.}
        Five synchronized streams---visual RGB, visual flow, tactile RGB,
        tactile flow, and marker motion---are tokenized, concatenated, and
        fused by four layers of global self-attention. A shared attention
        readout uses task--property queries to aggregate tokens from each
        property's designated sensing sequence for scalar estimation.
        \textbf{(b) PhysGuide harness.} In stage~I, the LLM agent invokes registered sensing and estimation tools to acquire quantitative physical information. In stage~II, it combines these estimates with physical priors and current context to select atomic robot actions. Each action chunk returns execution feedback and updated observations to the same agent, while \texttt{observe()} supports on-demand observation queries.}
\label{fig:architecture}
\end{figure*}
\section{Method}
\label{sec:method}

\subsection{Problem Setup and Overview}
\label{sec:method_overview}

We consider manipulation tasks whose action selection depends on initially unknown physical properties $\boldsymbol{\theta}_k$. Given task instruction $l_{\mathrm{main}}$, PhysGuide acquires property estimates $\hat{\boldsymbol{\theta}}_k$ through active interaction and a frozen shared estimator, then uses these estimates to guide subsequent manipulation. The agent policy is formulated as
\begin{equation}
u_t \sim \pi_{\psi}\!\left(
\cdot \mid
l_{\mathrm{main}},
l_{\mathrm{phys}}(\hat{\boldsymbol{\theta}}_k),
o_t,H_t,C
\right),
\label{eq:agent_policy}
\end{equation}
where $u_t$ is a tool call with its arguments, $o_t$ comprises visual, tactile, and proprioceptive observations, $H_t$ is the interaction history, and $C$ contains calibration, equipment specifications, and physical priors. The prompt $l_{\mathrm{phys}}$ encodes estimated property values, units, and meanings and remains empty until estimation is complete, unifying perception and property-guided manipulation within a single agent session.

\subsection{Active Physical Perception}
\label{sec:active_perception}
\label{sec:estimator}

Our active physical perception approach combines controlled
interactions with a shared visuo-tactile estimator to infer
task-relevant physical properties. The interactions elicit
property-dependent responses, which are integrated across
time and modalities to obtain quantitative estimates for
subsequent action selection.

\paragraph{Controlled interactions.}
Each task specifies an ordered set of sensing protocols
$\mathcal{B}_k$, which the agent invokes before manipulation.
Sliding reveals friction-dependent motion and contact
deformation; lifting and vertical excitation reveal
load-dependent responses; tilting reveals center-of-mass
asymmetry; rotational excitation reveals inertial response;
and loading--unloading provides deformation measurements
for estimating Young's modulus. Tasks involving multiple
unknown properties use complementary protocols.
Perception and subsequent manipulation involve the same
object in the same scene.

Each protocol records synchronized head and wrist RGB images,
bilateral tactile images, and marker trajectories.
Stage-aware sampling selects $T=24$ frames from informative
excitation and response phases to form sequence $S_b$.
All streams share the selected frame indices and retain
actual capture times for temporal encoding and velocity
computation.
Because contact responses depend on both physical properties
and applied interactions, consistent sensing protocols provide
comparable excitation across configurations, helping the
estimator associate temporal response differences with
physical variation.

\paragraph{Visuo-tactile encoding and fusion.}
As shown in Figure~\ref{fig:architecture}(a), the estimator
represents each sequence using five streams: visual RGB,
visual optical flow, tactile RGB, tactile optical flow,
and marker motion. Four ResNet-18 encoders~\cite{resnet}
process the image streams, with weights shared across
sensor sources within each stream. A point encoder with
attention pooling represents marker coordinates and
displacements, augmented with velocity embeddings.
Temporal, stream, sensor, spatial, and protocol embeddings
are added to the resulting tokens.

A shared global Transformer jointly processes the five
streams:
\begin{equation}
Z_{k,b} =
\mathcal{T}_{\phi}\!\left(
\operatorname{Concat}_{m=1}^{5} E_m(S_b);M_b
\right),
\label{eq:global_fusion}
\end{equation}
where $E_m$ denotes the token encoder for stream $m$,
and $M_b$ masks invalid tokens, including first-frame
optical flow. The Transformer comprises four pre-normalized
blocks with eight-head self-attention and a final layer
normalization. All valid tokens can attend to one another
from the first layer, allowing visual motion, contact
deformation, and marker dynamics to jointly inform
estimation. Fusion operates within each sensing sequence,
using the same encoder across tasks and protocols.

\paragraph{Physical-property estimation.}
Let $Z_{k,b}$ denote the fused representation of protocol
$b$ for task $k$, and let $r_k(p)$ identify the protocol
associated with property $p$. A learned task--property
query $q_{k,p}$ extracts information from the corresponding
sequence:
\begin{equation}
\begin{aligned}
h_{k,p} &=
\operatorname{Attn}_{\phi}
\left(q_{k,p},Z_{k,r_k(p)},Z_{k,r_k(p)}\right),\\
\hat{\theta}_{k,p} &= f_{k,p}(h_{k,p}),
\end{aligned}
\label{eq:property_readout}
\end{equation}
where $f_{k,p}$ is a scalar prediction head.
Sensory encoding, global fusion, and attention readout
are shared, while queries and prediction heads are specific
to each task--property pair.

For coupled tasks, each property is estimated from its
associated sensing sequence. For example, Platform
Balancing uses lifting to estimate mass and tilting to
estimate center-of-mass offset. This preserves the
correspondence between each estimate and its measurement;
the agent subsequently combines the estimates through
task-specific physical reasoning. We denote the complete
estimator by $F_\phi$.

\paragraph{Training objective.}
We train the estimator jointly across $K$ tasks using
\begin{equation}
\begin{aligned}
\mathcal{L}
&= \frac{1}{K}\sum_{k=1}^{K}
\mathbb{E}_{\mathcal{D}_k}[\mathcal{L}_k],\\
\mathcal{L}_k
&= \frac{1}{|\mathcal{P}_k|}
\sum_{p\in\mathcal{P}_k}
\ell_{\mathrm{SL1}}
\bigl(s_{k,p}(\hat{\theta}_{k,p}),
      s_{k,p}(\theta_{k,p})\bigr),
\end{aligned}
\label{eq:estimator_loss}
\end{equation}
where $\mathcal{D}_k$ and $\mathcal{P}_k$ denote the training
data and property set for task $k$, respectively, and
$\ell_{\mathrm{SL1}}$ is the Smooth-L1 loss.
The transformation $s_{k,p}$ normalizes targets using
training-set statistics, with a preceding log transform
for Young's modulus. Output mappings preserve signed
center-of-mass offsets and enforce positivity for mass,
friction, rotational inertia, and Young's modulus.
Averaging first over properties and then over tasks gives
each task equal weight. The trained estimator is frozen
during agent deployment.

\subsection{PhysGuide Agent Harness}
\label{sec:harness}

\paragraph{Physical information for decision-making.}
As shown in Figure~\ref{fig:architecture}(b), PhysGuide maintains a persistent LLM session that connects active perception, property estimation, and manipulation. The agent initiates predefined sensing protocols and obtains quantitative property estimates from the frozen shared estimator. These estimates, together with their units and physical meanings, form the physical-information prompt $l_{\mathrm{phys}}(\hat{\boldsymbol{\theta}}_k)$. Combined with task instructions, physical priors, and interaction history, this prompt provides explicit physical information for subsequent action selection. Observations comprise visual, tactile, and proprioceptive measurements. Dynamic object poses and ground-truth physical properties are not provided. The harness permits \texttt{estimate()} only after all required sensing protocols have completed and enables manipulation after recording the estimates. Repeated sensing or estimation calls return cached results, preventing redundant interactions from changing the measurement state. The agent selects tool calls within these stage constraints.

\paragraph{Physical reasoning and action selection.}
The agent combines estimated properties with the physical relationships in $C$ to make continuous and discrete action choices. Geometric quantities, such as distances and object dimensions, are inferred from observations or obtained from calibration. For Targeted Sliding, the agent uses the estimated friction coefficient $\hat{\mu}$ and the post-release distance $s$ to the target to compute a continuous release-speed target:
\begin{equation}
v_{\mathrm{release}}^2 \approx 2\hat{\mu}gs,
\label{eq:release_speed}
\end{equation}
where $g$ is gravitational acceleration. This approximation assumes horizontal motion under Coulomb friction and zero terminal speed. For Load Selection, the agent combines the estimated Young's modulus $\hat{E}$ with the soft block's geometry and target compression to determine the required load. It then makes a discrete choice among available pressing blocks, selecting a mass expected to produce the target deformation. These examples illustrate how actively acquired physical information guides both continuous motion parameters and discrete object selection.

\paragraph{Closed-loop execution.}
The agent expresses its decisions through action primitives for Cartesian motion, gripper control, device actuation, holding, and stopping. A shared executor carries out the commands within robot limits and returns updated observations and execution feedback. The agent uses this feedback to assess task progress, verify contact or release, and refine subsequent actions. Task progress is therefore evaluated from observed outcomes rather than commanded targets alone.

The scene and interaction history are preserved from perception through manipulation, maintaining the correspondence between acquired property estimates and the object being manipulated. This yields a closed-loop process in which active interaction provides physical information, physical reasoning determines action parameters, and execution feedback informs subsequent decisions. Algorithm~\ref{alg:physguide} summarizes the interaction procedure.

\begin{algorithm}[t]
\caption{PhysGuide interaction loop}
\label{alg:physguide}
\begin{algorithmic}[1]
\Require Task $k$, instruction $l_{\mathrm{main}}$, context $C$, ordered protocols $\mathcal{B}_k$, frozen estimator $F_\phi$, policy $\pi_\psi$
\State Initialize agent session with empty $l_{\mathrm{phys}}$
\State $t\gets0$, $H_0\gets\varnothing$, $o_0\gets\texttt{observe}()$
\While{the episode is active}
    \State Select tool call $u_t$ using Eq.~\eqref{eq:agent_policy}
    \State Validate arguments and stage constraints
    \If{$u_t$ repeats a completed sensing or estimation call}
        \State Retrieve the cached result
    \ElsIf{$u_t$ calls \texttt{active\_perception}$(b)$}
        \State Execute the next sensing protocol $b$
        \State Store the sampled sequence $S_b$
    \ElsIf{$u_t$ calls \texttt{estimate}}
        \State Verify completion of all protocols in $\mathcal{B}_k$
        \State $\hat{\boldsymbol{\theta}}_k\gets F_\phi(k,\{S_b\}_{b\in\mathcal{B}_k})$
        \State Form $l_{\mathrm{phys}}(\hat{\boldsymbol{\theta}}_k)$
        \State Enable manipulation
    \ElsIf{$u_t$ calls \texttt{act\_chunk}}
        \State Execute the action chunk
    \ElsIf{$u_t$ calls \texttt{observe}}
        \State Read the current observation
    \EndIf
    \State Receive result $r_t$ and observation $o_{t+1}$
    \State $H_{t+1}\gets\operatorname{Append}(H_t,o_t,u_t,r_t)$
    \State $t\gets t+1$
\EndWhile
\end{algorithmic}
\end{algorithm}
\begin{figure*}[t]
    \centering
    \includegraphics[width=\linewidth]{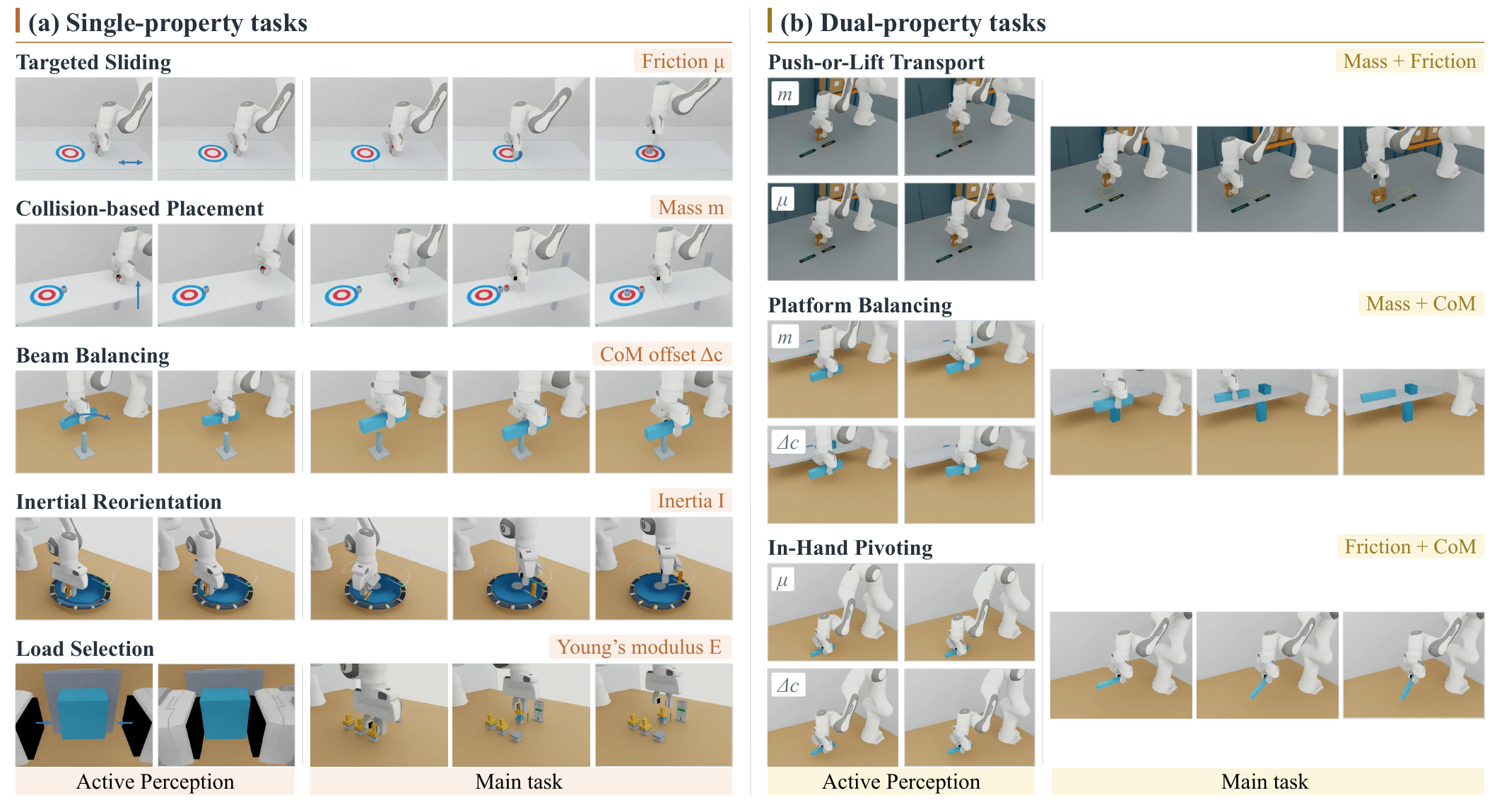}
    \caption{\textbf{Overview of PhysVarBench.}
    \textbf{(a)} Five single-property tasks cover friction, mass, center-of-mass offset, rotational inertia, and Young's modulus, respectively.
    \textbf{(b)} Three dual-property tasks involve coupled dependencies on mass and friction, mass and center-of-mass offset, or friction and center-of-mass offset, respectively.
    Each row illustrates two stages: \emph{active physical perception}, where controlled interactions elicit informative physical responses, and the \emph{main task}, where manipulation requires accounting for the designated unknown properties.
    We show two frames from each sensing interaction and three main-task frames to highlight the exploratory actions and task progression.}
    \label{fig:physvarbench}
\end{figure*}
\section{PhysVarBench}
\label{sec:physvarbench}

We introduce PhysVarBench to evaluate whether manipulation
policies adapt their actions to variations in task-relevant
physical properties. The benchmark comprises eight simulation
tasks with individual and coupled physical dependencies,
together with interaction data and manipulation demonstrations
for training and evaluating agent, VLA, and WAM policies.

\subsection{Tasks and Physical Variation}
\label{sec:physvarbench_tasks}

PhysVarBench covers friction, mass, center-of-mass offset,
rotational inertia, and Young's modulus.
Five tasks involve a single unknown property, while three
involve paired dependencies: mass and friction, mass and
center of mass, or friction and center of mass.
Within each task, designated physical properties vary while
the objective, observation setup, and evaluation criteria
remain fixed. These variations require adaptation of both
continuous action parameters and discrete manipulation
choices. Figure~\ref{fig:physvarbench} summarizes the tasks
and their perception and manipulation stages. In Push-or-Lift Transport, mass and friction jointly determine the feasible transport mode under load-capacity constraints. Such tasks assess whether policies combine multiple physical properties to choose a manipulation strategy before parameterizing and executing it.

\subsection{Data and Policy Interfaces}
\label{sec:physvarbench_data}

The benchmark provides 1,800 property-labeled interaction
episodes and 840 manipulation demonstrations.
Interaction episodes pair synchronized visual, tactile,
and marker observations with quantitative property labels
for learning physical-property estimation.
Manipulation demonstrations provide task instructions,
observations, actions, and timestamps for policy learning.
Available inputs include head and wrist RGB images,
bilateral tactile images, robot proprioception, and declared
calibration and equipment information.
Ground-truth physical properties and dynamic object states
are excluded from policy inputs during evaluation.
Policies interact through tool interfaces or model-specific
adapters. The modalities and context used by each model
are specified in the supplementary materials.

\subsection{Evaluation Protocol}
\label{sec:physvarbench_protocol}

Learning data are partitioned by physical-parameter
configuration, with all frames, sensing sequences, and
repeated acquisitions from the same configuration assigned
to one split. Normalization statistics are computed from
training data, and validation data are used for model
selection. Policy evaluation uses predefined physical
conditions and random seeds, with 100 trials per task.
Success is determined from executed trajectories using
task-specific outcome criteria, including release,
stability, and transport-mode requirements where applicable.
We report per-task success rates and their unweighted mean
across all eight tasks, with infrastructure interruptions
reported separately from task failures.

\section{Experiments}
\label{sec:experiments}

\begin{table}[!t]
\centering
\small
\setlength{\tabcolsep}{6pt}
\caption{Estimation results on the development validation split (seed 20261028), macro-averaged over eight tasks. Accuracy is Acc@2\%. Best results are bold.}
\label{tab:predictor_architecture}
\begin{tabular}{@{}lrr@{}}
\toprule
Architecture
& \shortstack{Avg. NMAE\\(\%) $\downarrow$}
& \shortstack{Accuracy\\(\%) $\uparrow$} \\
\midrule
Hierarchical Transformer & 0.63 & 94.75 \\
Late-fusion Transformer & 0.65 & 95.00 \\
Frame-level BiGRU & 0.72 & 93.08 \\
Bottleneck Transformer & 0.58 & 95.17 \\
TCN & 0.63 & 94.50 \\
Bidirectional Mamba & 0.53 & 96.75 \\
LMF & 0.67 & 94.08 \\
\midrule
Global Transformer (ours) & \textbf{0.52} & \textbf{98.00} \\
\bottomrule
\end{tabular}
\end{table}

\begin{table*}[!t]
\centering
\small
\setlength{\tabcolsep}{3pt}
\caption{Main policy comparison on PhysVarBench: task success rates (\%) and their macro average.}
\label{tab:main_policy}
\begin{tabular}{l*{9}{c}}
\toprule
Policy & \shortstack{Targeted\\Sliding} & \shortstack{Collision-based\\Placement} & \shortstack{Beam\\Balancing} & \shortstack{Inertial\\Reorientation} & \shortstack{Load\\Selection} & \shortstack{Push-or-Lift\\Transport} & \shortstack{Platform\\Balancing} & \shortstack{In-Hand\\Pivoting} & Mean \\
\midrule
$\pi_{0.5}$ & 24 & 10 & 13 & 7 & 13 & 6 & 18 & 4 & 11.88 \\
N0-VTLA & 31 & 17 & 29 & 10 & 25 & 20 & 23 & 8 & 20.38 \\
Fast-WAM & 13 & 10 & 11 & 3 & 9 & 8 & 12 & 2 & 8.50 \\
N0-TWAM & 26 & 20 & 22 & 12 & 13 & 15 & 20 & 11 & 17.38 \\
\midrule
PhysGuide & \textbf{100} & \textbf{85} & \textbf{98} & \textbf{43} & \textbf{56} & \textbf{59} & \textbf{63} & \textbf{40} & \textbf{68.00} \\
\bottomrule
\end{tabular}
\end{table*}

\begin{table*}[!t]
\begin{minipage}[t]{0.48\textwidth}
\centering
\small
\setlength{\tabcolsep}{4pt}
\caption{Mean SR (\%) with and without property conditioning. Baselines use GT properties during training and estimated properties during evaluation. $\Delta$ denotes percentage-point gains.}
\label{tab:property_augmented}
\begin{tabular}{lccc}
\toprule
Policy & \shortstack{Without\\properties} & \shortstack{With\\properties} & $\Delta$ \\
\midrule
$\pi_{0.5}$ & 11.88 & 16.13 & 4.25 \\
N0-VTLA & 20.38 & 23.88 & 3.50 \\
Fast-WAM & 8.50 & 8.63 & 0.13 \\
N0-TWAM & 17.38 & 19.25 & 1.88 \\
\midrule
PhysGuide & 23.50 & 68.00 & 44.50 \\
\bottomrule
\end{tabular}
\end{minipage}\hfill
\begin{minipage}[t]{0.48\textwidth}
\centering
\small
\setlength{\tabcolsep}{4pt}
\caption{PhysGuide ablations. E: property estimates. F: formula hints. C: camera calibration. SR is the mean success rate (\%).}
\label{tab:policy_ablation}
\begin{tabular}{lcccc}
\toprule
Variant & E & F & C & SR \\
\midrule
Full PhysGuide & $\checkmark$ & $\checkmark$ & $\checkmark$ & \textbf{68.00} \\
w/o estimator & -- & $\checkmark$ & $\checkmark$ & 23.50 \\
w/o formula hints & $\checkmark$ & -- & $\checkmark$ & 57.38 \\
w/o camera calibration & $\checkmark$ & $\checkmark$ & -- & 24.88 \\
\bottomrule
\end{tabular}
\end{minipage}
\end{table*}

We evaluate PhysGuide on PhysVarBench following Sec.~\ref{sec:physvarbench} and on four real-world tasks (Sec.~\ref{sec:exp_real_world}). PhysGuide and its ablations use GPT-6.1 Sol with medium reasoning effort. Baselines include $\pi_{0.5}$~\cite{pi05}, N0-VTLA~\cite{n0vtla}, Fast-WAM~\cite{fastwam}, and N0-TWAM~\cite{n0twam}. We report per-task success rate (SR) and its macro average within each evaluation setting.

\subsection{Physical-Property Estimation}
\label{sec:exp_predictor}

We compare our global Transformer with seven alternatives spanning hierarchical, late-fusion, and bottleneck Transformers, frame-level BiGRU, temporal convolutional networks (TCN), bidirectional Mamba, and low-rank multimodal fusion (Table~\ref{tab:predictor_architecture}). All use the same five input streams, 24-frame sampling, data splits, and training protocol. We select one joint checkpoint per architecture by macro-averaged validation Smooth-L1 loss. Results are reported on the same development validation split using a single training seed.

Normalized MAE (NMAE) divides MAE by each property's predefined range and expresses it as a percentage. Acc@2\% is the fraction of predictions with absolute error within 2\% of that range. We average repeated acquisitions within parameter configurations, then configurations, properties within each task, and the eight tasks equally.

Our estimator achieves the best NMAE (0.52\%) and accuracy (98.00\%), outperforming bidirectional Mamba, the strongest alternative, on both metrics. We freeze this checkpoint for policy evaluation.

\subsection{Policy Evaluation on PhysVarBench}
\label{sec:exp_policy}

The main comparison evaluates closed-loop manipulation across all eight tasks. Baselines use their supported sensory observations, proprioception, and instructions without supplied property estimates. PhysGuide acquires these estimates through active perception and uses them to guide action selection.

PhysGuide achieves 68.00\% mean SR, exceeding the strongest baseline, N0-VTLA (20.38\%), by 47.63 percentage points and leading on all eight tasks (Table~\ref{tab:main_policy}). Its mean SR is 76.40\% on single-property tasks and 54.00\% on coupled-property tasks, showing that the latter remain more challenging. Inertial Reorientation and In-Hand Pivoting have the lowest success rates.

\begin{figure*}[!t]
    \centering
    \includegraphics[width=\linewidth]{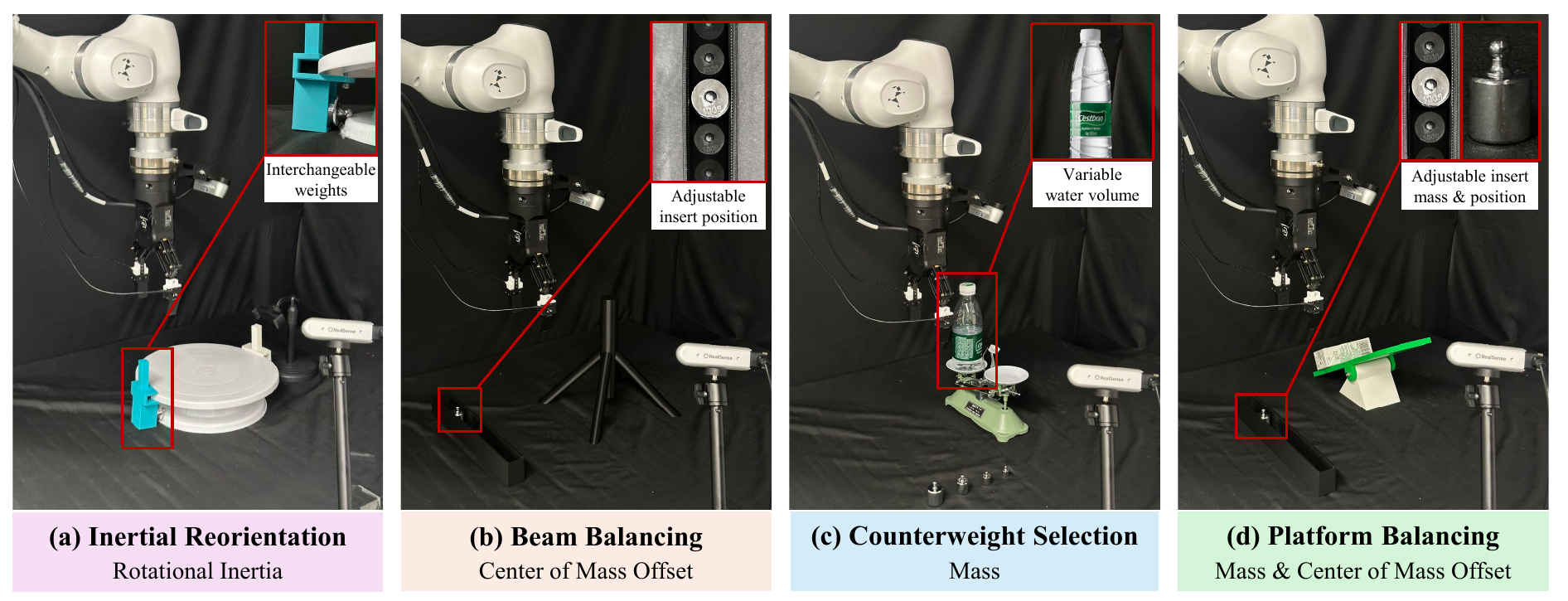}
    \caption{\textbf{Real-world experimental setups.}
Panels~(a)--(c) show single-property tasks, while panel~(d) shows a dual-property task.
Red boxes and insets highlight the mechanisms used to vary the designated physical properties.}
\label{fig:real_world_setup}
\end{figure*}

\subsection{Ablation Studies}
\label{sec:exp_ablation}

\paragraph{Property information across policies.}
For each baseline, we train a property-conditioned variant by appending a short sentence describing the ground-truth physical properties to each demonstration's task prompt. The sentence specifies the task-relevant property names, values, and units. At evaluation, we fill the same template with estimates from the frozen estimator after active perception, so the baselines receive the same estimated physical information as PhysGuide rather than ground-truth values. We compare these variants with their counterparts trained and evaluated without property conditioning (Table~\ref{tab:property_augmented}). Property conditioning improves baseline SR by 0.13--4.25 percentage points, with N0-VTLA reaching the highest mean SR of 23.88\%. PhysGuide reaches 68.00\%, exceeding this baseline by 44.13 percentage points, while removing its estimates reduces SR to 23.50\%. The remaining gap indicates that incorporating physical properties into both training and evaluation through task prompts does not enable the evaluated baselines to match PhysGuide's use of estimates for physical reasoning and action selection.

\paragraph{PhysGuide components.}
We separately remove property estimates, supplied formula hints, and camera calibration while keeping the LLM and evaluation protocol fixed (Table~\ref{tab:policy_ablation}). Without the estimator, the agent still performs active perception and receives the resulting observations, but no numerical property estimates. SR drops from 68.00\% to 23.50\%, showing the benefit of quantitative estimates beyond the exploratory observations alone. Without formula hints, the agent retains property estimates and its pretrained physical knowledge but receives no task-specific equations or derivation hints. SR remains at 57.38\%, indicating that supplied equations aid the use of physical information but do not account for the full performance gain. Without camera calibration, we retain observations, physical guidance, and cached property estimates but withhold agent-visible calibration metadata. SR drops by 43.13 percentage points to 24.88\%, supporting the role of camera geometry in action selection.
\subsection{Real-World Evaluation}
\label{sec:exp_real_world}

We deploy PhysGuide on a Franka Research 3 robot with a parallel-jaw gripper, wrist and third-person RealSense D435 cameras, and bilateral Xense tactile sensors. The same harness connects prerecorded sensing motions, the trained estimator, and agent decisions with execution feedback. Thus, the real-world evaluation retains the perception, estimation, and manipulation stages used in simulation.

\begin{table}[!t]
\centering
\small
\setlength{\tabcolsep}{4pt}
\caption{Real-world task success rates (\%), evaluated over 20 trials per task and policy. Columns (a)--(d) correspond to the tasks in Fig.~\ref{fig:real_world_setup}. Mean averages the four tasks.}
\label{tab:real_world}
\begin{tabular*}{\linewidth}{@{\extracolsep{\fill}}lccccc@{}}
\toprule
Policy & (a) & (b) & (c) & (d) & Mean \\
\midrule
$\pi_{0.5}$ & 5 & 10 & 20 & 15 & 12.50 \\
N0-VTLA & 5 & 10 & 15 & 10 & 10.00 \\
Fast-WAM & 0 & 10 & 10 & 5 & 6.25 \\
N0-TWAM & 5 & 15 & 10 & 5 & 8.75 \\
\midrule
PhysGuide & \textbf{15} & \textbf{65} & \textbf{70} & \textbf{55} & \textbf{51.25} \\
\bottomrule
\end{tabular*}
\end{table}

Figure~\ref{fig:real_world_setup} shows four tasks with inexpensive, reconfigurable objects. Inertial Reorientation varies turntable inertia through interchangeable weights. Beam Balancing varies center-of-mass offset by moving a fixed-mass insert. Counterweight Selection varies bottle mass through water volume. Platform Balancing varies both insert mass and position, requiring beam placement that offsets the platform's initial moment to restore balance. Using these setups, we collect 100 property-labeled active-perception sequences per task to train the estimator and 100 expert manipulation demonstrations per task to train the four baseline policies.

Each policy is evaluated over 20 trials per task. PhysGuide achieves 51.25\% mean SR, outperforming the strongest baseline, $\pi_{0.5}$ (12.50\%), by 38.75 percentage points and leading on all four tasks (Table~\ref{tab:real_world}). The gains span single-property and coupled-property tasks. Inertial Reorientation remains difficult, with only 15\% success for PhysGuide and at most 5\% for the baselines.

\section{Conclusion}
\label{sec:conclusion}

We presented PhysGuide, an agent framework that combines active physical perception with quantitative physical-property estimation and LLM-based reasoning. A shared global Transformer estimator recovers task-relevant properties from controlled interactions, while the harness enables the agent to acquire and use these estimates for closed-loop manipulation. We also introduced PhysVarBench, an eight-task benchmark supporting training and evaluation of agent, VLA, and WAM policies under controlled physical variation. PhysGuide achieves 68.00\% mean success on PhysVarBench and 51.25\% across four real-world tasks, exceeding the strongest baselines by 47.63 and 38.75 percentage points, respectively. These results support integrating interactive physical perception into agent policies for manipulation with individual and coupled physical dependencies.
\section*{LLM Usage Statement}
Codex was used to assist with coding, manuscript polishing, and result visualization. All AI-assisted outputs were reviewed and verified by the authors, who take full responsibility for this work.

{
    \small
    \bibliographystyle{ieeenat_fullname}
    \bibliography{main}

@article{pi05,
  author = {{Physical Intelligence} and Kevin Black and Noah Brown and James Darpinian and Karan Dhabalia and Danny Driess and Adnan Esmail and Michael Equi and Chelsea Finn and Niccolo Fusai and Manuel Y. Galliker and Dibya Ghosh and Lachy Groom and Karol Hausman and Brian Ichter and Szymon Jakubczak and Tim Jones and Liyiming Ke and Devin LeBlanc and Sergey Levine and Adrian Li-Bell and Mohith Mothukuri and Suraj Nair and Karl Pertsch and Allen Z. Ren and Lucy Xiaoyang Shi and Laura Smith and Jost Tobias Springenberg and Kyle Stachowicz and James Tanner and Quan Vuong and Homer Walke and Anna Walling and Haohuan Wang and Lili Yu and Ury Zhilinsky},
  title = {{$\pi_{0.5}$}: A Vision-Language-Action Model with Open-World Generalization},
  journal = {arXiv preprint arXiv:2504.16054},
  year = {2025},
  url = {https://arxiv.org/abs/2504.16054}
}

@article{openvla,
  author = {Moo Jin Kim and Karl Pertsch and Siddharth Karamcheti and Ted Xiao and Ashwin Balakrishna and Suraj Nair and Rafael Rafailov and Ethan Foster and Grace Lam and Pannag Sanketi and Quan Vuong and Thomas Kollar and Benjamin Burchfiel and Russ Tedrake and Dorsa Sadigh and Sergey Levine and Percy Liang and Chelsea Finn},
  title = {{OpenVLA}: An Open-Source Vision-Language-Action Model},
  journal = {arXiv preprint arXiv:2406.09246},
  year = {2024},
  url = {https://arxiv.org/abs/2406.09246}
}

@article{fastwam,
  author = {Tianyuan Yuan and Zibin Dong and Yicheng Liu and Hang Zhao},
  title = {{Fast-WAM}: Do World Action Models Need Test-time Future Imagination?},
  journal = {arXiv preprint arXiv:2603.16666},
  year = {2026},
  url = {https://arxiv.org/abs/2603.16666}
}

@techreport{n0vtla,
  author = {{NeoteAI Team} and {Fudan TEAI Team}},
  title = {{N0-VTLA}: Scaling Vision-Tactile-Language-Action Model with Latent Tactile Tokens},
  institution = {NeoteAI and Fudan TEAI},
  year = {2026},
  month = jul,
  url = {https://research.neoteai.com/assets/n0-vtla-report.pdf}
}

@techreport{n0twam,
  author = {{NeoteAI Team} and {Fudan TEAI Team}},
  title = {{N0-TWAM}: Scaling Tactile-Native World Action Model for Contact-Rich Manipulation},
  institution = {NeoteAI and Fudan TEAI},
  year = {2026},
  month = jul,
  url = {https://research.neoteai.com/assets/n0-twam-report.pdf}
}

@article{interactive,
  author = {Jeannette Bohg and Karol Hausman and Bharath Sankaran and Oliver Brock and Danica Kragic and Stefan Schaal and Gaurav S. Sukhatme},
  title = {Interactive Perception: Leveraging Action in Perception and Perception in Action},
  journal = {IEEE Transactions on Robotics},
  volume = {33},
  number = {6},
  pages = {1273--1291},
  year = {2017},
  doi = {10.1109/TRO.2017.2721939},
  url = {https://arxiv.org/abs/1604.03670}
}

@article{gelsight,
  author = {Wenzhen Yuan and Siyuan Dong and Edward H. Adelson},
  title = {{GelSight}: High-Resolution Robot Tactile Sensors for Estimating Geometry and Force},
  journal = {Sensors},
  volume = {17},
  number = {12},
  pages = {2762},
  year = {2017},
  doi = {10.3390/s17122762},
  url = {https://pmc.ncbi.nlm.nih.gov/articles/PMC5751610/}
}

@article{tacex,
  author = {Duc Huy Nguyen and Tim Schneider and Guillaume Duret and Alap Kshirsagar and Boris Belousov and Jan Peters},
  title = {{TacEx}: {GelSight} Tactile Simulation in {Isaac Sim}---Combining Soft-Body and Visuotactile Simulators},
  journal = {arXiv preprint arXiv:2411.04776},
  year = {2024},
  url = {https://arxiv.org/abs/2411.04776}
}

@article{difftactile,
  author = {Zilin Si and Gu Zhang and Qingwei Ben and Branden Romero and Zhou Xian and Chao Liu and Chuang Gan},
  title = {{DiffTactile}: A Physics-based Differentiable Tactile Simulator for Contact-rich Robotic Manipulation},
  journal = {arXiv preprint arXiv:2403.08716},
  year = {2024},
  url = {https://arxiv.org/abs/2403.08716}
}

@article{codepolicies,
  author = {Jacky Liang and Wenlong Huang and Fei Xia and Peng Xu and Karol Hausman and Brian Ichter and Pete Florence and Andy Zeng},
  title = {Code as Policies: Language Model Programs for Embodied Control},
  journal = {arXiv preprint arXiv:2209.07753},
  year = {2022},
  url = {https://arxiv.org/abs/2209.07753}
}

@article{voxposer,
  author = {Wenlong Huang and Chen Wang and Ruohan Zhang and Yunzhu Li and Jiajun Wu and Li Fei-Fei},
  title = {{VoxPoser}: Composable {3D} Value Maps for Robotic Manipulation with Language Models},
  journal = {arXiv preprint arXiv:2307.05973},
  year = {2023},
  url = {https://arxiv.org/abs/2307.05973}
}

@article{libero,
  author = {Bo Liu and Yifeng Zhu and Chongkai Gao and Yihao Feng and Qiang Liu and Yuke Zhu and Peter Stone},
  title = {{LIBERO}: Benchmarking Knowledge Transfer for Lifelong Robot Learning},
  journal = {arXiv preprint arXiv:2306.03310},
  year = {2023},
  url = {https://arxiv.org/abs/2306.03310}
}

@article{univtac,
  author = {Baijun Chen and Weijie Wan and Tianxing Chen and Xianda Guo and Congsheng Xu and Yuanyang Qi and Haojie Zhang and Longyan Wu and Tianling Xu and Zixuan Li and Yizhe Wu and Rui Li and Xiaokang Yang and Ping Luo and Wei Sui and Yao Mu},
  title = {{UniVTAC}: A Unified Simulation Platform for Visuo-Tactile Manipulation Data Generation, Learning, and Benchmarking},
  journal = {arXiv preprint arXiv:2602.10093},
  year = {2026},
  url = {https://arxiv.org/abs/2602.10093}
}

@inproceedings{resnet,
  author = {Kaiming He and Xiangyu Zhang and Shaoqing Ren and Jian Sun},
  title = {Deep Residual Learning for Image Recognition},
  booktitle = {Proceedings of the IEEE Conference on Computer Vision and Pattern Recognition},
  year = {2016},
  pages = {770--778},
  url = {https://arxiv.org/abs/1512.03385}
}

@inproceedings{physics101,
  author = {Jiajun Wu and Joseph J. Lim and Hongyi Zhang and Joshua B. Tenenbaum and William T. Freeman},
  title = {Physics 101: Learning Physical Object Properties from Unlabeled Videos},
  booktitle = {British Machine Vision Conference},
  year = {2016},
  url = {https://phys101.csail.mit.edu/papers/phys101_bmvc.pdf}
}

@article{octopi,
  author = {Samson Yu and Kelvin Lin and Anxing Xiao and Jiafei Duan and Harold Soh},
  title = {{Octopi}: Object Property Reasoning with Large Tactile-Language Models},
  journal = {arXiv preprint arXiv:2405.02794},
  year = {2024},
  url = {https://arxiv.org/abs/2405.02794}
}

@article{vitacphys,
  author = {Yiwen Liu and Yujun Zhu and Kui Jia and Zhao Liao and Yangwei You and Shuaijun Wang},
  title = {{ViTacPhys}: Physical Property-Aware Grasping from Human Visual-Tactile Demonstrations},
  journal = {arXiv preprint arXiv:2608.21355},
  year = {2026},
  url = {https://arxiv.org/abs/2608.21355}
}

@article{dreamzero,
  author = {Seonghyeon Ye and Yunhao Ge and Kaiyuan Zheng and Shenyuan Gao and Sihyun Yu and George Kurian and Suneel Indupuru and You Liang Tan and Chuning Zhu and Jiannan Xiang and Ayaan Malik and Kyungmin Lee and William Liang and Nadun Ranawaka and Jiasheng Gu and Yinzhen Xu and Guanzhi Wang and Fengyuan Hu and Avnish Narayan and Johan Bjorck and Jing Wang and Gwanghyun Kim and Dantong Niu and Ruijie Zheng and Yuqi Xie and Jimmy Wu and Qi Wang and Ryan Julian and Danfei Xu and Yilun Du and Yevgen Chebotar and Scott Reed and Jan Kautz and Yuke Zhu and Linxi {Jim} Fan and Joel Jang},
  title = {World Action Models are Zero-shot Policies},
  journal = {arXiv preprint arXiv:2602.15922},
  year = {2026},
  url = {https://arxiv.org/abs/2602.15922}
}

@article{saycan,
  author = {Michael Ahn and Anthony Brohan and Noah Brown and Yevgen Chebotar and Omar Cortes and Byron David and Chelsea Finn and Chuyuan Fu and Keerthana Gopalakrishnan and Karol Hausman and Alex Herzog and Daniel Ho and Jasmine Hsu and Julian Ibarz and Brian Ichter and Alex Irpan and Eric Jang and Rosario Jauregui Ruano and Kyle Jeffrey and Sally Jesmonth and Nikhil J. Joshi and Ryan Julian and Dmitry Kalashnikov and Yuheng Kuang and Kuang-Huei Lee and Sergey Levine and Yao Lu and Linda Luu and Carolina Parada and Peter Pastor and Jornell Quiambao and Kanishka Rao and Jarek Rettinghouse and Diego Reyes and Pierre Sermanet and Nicolas Sievers and Clayton Tan and Alexander Toshev and Vincent Vanhoucke and Fei Xia and Ted Xiao and Peng Xu and Sichun Xu and Mengyuan Yan and Andy Zeng},
  title = {Do As I Can, Not As I Say: Grounding Language in Robotic Affordances},
  journal = {arXiv preprint arXiv:2204.01691},
  year = {2022},
  url = {https://arxiv.org/abs/2204.01691}
}

@article{showharness,
  author = {Yanzhe Chen and Zechen Bai and Zhijun Cao and Wenzheng Zeng and Kevin Qinghong Lin and Yiqi Lin and Guoqiang Liang and Kevin Yuchen Ma and Qiming Huang and Mike Zheng Shou},
  title = {{Show-Harness}: Just a {VLM} Agent Can Play Robots},
  journal = {arXiv preprint arXiv:2609.10522},
  year = {2026},
  url = {https://arxiv.org/abs/2609.10522}
}

@article{rt1,
  author = {Anthony Brohan and Noah Brown and Justice Carbajal and Yevgen Chebotar and Joseph Dabis and Chelsea Finn and Keerthana Gopalakrishnan and Karol Hausman and Alex Herzog and Jasmine Hsu and Julian Ibarz and Brian Ichter and Alex Irpan and Tomas Jackson and Sally Jesmonth and Nikhil J Joshi and Ryan Julian and Dmitry Kalashnikov and Yuheng Kuang and Isabel Leal and Kuang-Huei Lee and Sergey Levine and Yao Lu and Utsav Malla and Deeksha Manjunath and Igor Mordatch and Ofir Nachum and Carolina Parada and Jodilyn Peralta and Emily Perez and Karl Pertsch and Jornell Quiambao and Kanishka Rao and Michael Ryoo and Grecia Salazar and Pannag Sanketi and Kevin Sayed and Jaspiar Singh and Sumedh Sontakke and Austin Stone and Clayton Tan and Huong Tran and Vincent Vanhoucke and Steve Vega and Quan Vuong and Fei Xia and Ted Xiao and Peng Xu and Sichun Xu and Tianhe Yu and Brianna Zitkovich},
  title = {{RT-1: Robotics Transformer for Real-World Control at Scale}},
  journal = {arXiv preprint arXiv:2212.06817},
  year = {2022},
  url = {https://arxiv.org/abs/2212.06817}
}

@article{rt2,
  author = {Anthony Brohan and Noah Brown and Justice Carbajal and Yevgen Chebotar and Xi Chen and Krzysztof Choromanski and Tianli Ding and Danny Driess and Avinava Dubey and Chelsea Finn and Pete Florence and Chuyuan Fu and Montse Gonzalez Arenas and Keerthana Gopalakrishnan and Kehang Han and Karol Hausman and Alexander Herzog and Jasmine Hsu and Brian Ichter and Alex Irpan and Nikhil Joshi and Ryan Julian and Dmitry Kalashnikov and Yuheng Kuang and Isabel Leal and Lisa Lee and Tsang-Wei Edward Lee and Sergey Levine and Yao Lu and Henryk Michalewski and Igor Mordatch and Karl Pertsch and Kanishka Rao and Krista Reymann and Michael Ryoo and Grecia Salazar and Pannag Sanketi and Pierre Sermanet and Jaspiar Singh and Anikait Singh and Radu Soricut and Huong Tran and Vincent Vanhoucke and Quan Vuong and Ayzaan Wahid and Stefan Welker and Paul Wohlhart and Jialin Wu and Fei Xia and Ted Xiao and Peng Xu and Sichun Xu and Tianhe Yu and Brianna Zitkovich},
  title = {{RT-2: Vision-Language-Action Models Transfer Web Knowledge to Robotic Control}},
  journal = {arXiv preprint arXiv:2307.15818},
  year = {2023},
  url = {https://arxiv.org/abs/2307.15818}
}

@article{rtx,
  author = {{Open X-Embodiment Collaboration}},
  title = {{Open X-Embodiment: Robotic Learning Datasets and RT-X Models}},
  journal = {arXiv preprint arXiv:2310.08864},
  year = {2023},
  url = {https://arxiv.org/abs/2310.08864}
}

@article{octo,
  author = {{Octo Model Team} and Dibya Ghosh and Homer Walke and Karl Pertsch and Kevin Black and Oier Mees and Sudeep Dasari and Joey Hejna and Tobias Kreiman and Charles Xu and Jianlan Luo and You Liang Tan and Lawrence Yunliang Chen and Pannag Sanketi and Quan Vuong and Ted Xiao and Dorsa Sadigh and Chelsea Finn and Sergey Levine},
  title = {{Octo: An Open-Source Generalist Robot Policy}},
  journal = {arXiv preprint arXiv:2405.12213},
  year = {2024},
  url = {https://arxiv.org/abs/2405.12213}
}

@article{pi0,
  author = {Kevin Black and Noah Brown and Danny Driess and Adnan Esmail and Michael Equi and Chelsea Finn and Niccolo Fusai and Lachy Groom and Karol Hausman and Brian Ichter and Szymon Jakubczak and Tim Jones and Liyiming Ke and Sergey Levine and Adrian Li-Bell and Mohith Mothukuri and Suraj Nair and Karl Pertsch and Lucy Xiaoyang Shi and James Tanner and Quan Vuong and Anna Walling and Haohuan Wang and Ury Zhilinsky},
  title = {{$\pi_0$: A Vision-Language-Action Flow Model for General Robot Control}},
  journal = {arXiv preprint arXiv:2410.24164},
  year = {2024},
  url = {https://arxiv.org/abs/2410.24164}
}

@article{grootn1,
  author = {{NVIDIA} and Johan Bjorck and Fernando Casta{\~n}eda and Nikita Cherniadev and Xingye Da and Runyu Ding and Linxi "Jim" Fan and Yu Fang and Dieter Fox and Fengyuan Hu and Spencer Huang and Joel Jang and Zhenyu Jiang and Jan Kautz and Kaushil Kundalia and Lawrence Lao and Zhiqi Li and Zongyu Lin and Kevin Lin and Guilin Liu and Edith Llontop and Loic Magne and Ajay Mandlekar and Avnish Narayan and Soroush Nasiriany and Scott Reed and You Liang Tan and Guanzhi Wang and Zu Wang and Jing Wang and Qi Wang and Jiannan Xiang and Yuqi Xie and Yinzhen Xu and Zhenjia Xu and Seonghyeon Ye and Zhiding Yu and Ao Zhang and Hao Zhang and Yizhou Zhao and Ruijie Zheng and Yuke Zhu},
  title = {{GR00T N1: An Open Foundation Model for Generalist Humanoid Robots}},
  journal = {arXiv preprint arXiv:2503.14734},
  year = {2025},
  url = {https://arxiv.org/abs/2503.14734}
}

@article{innermonologue,
  author = {Wenlong Huang and Fei Xia and Ted Xiao and Harris Chan and Jacky Liang and Pete Florence and Andy Zeng and Jonathan Tompson and Igor Mordatch and Yevgen Chebotar and Pierre Sermanet and Noah Brown and Tomas Jackson and Linda Luu and Sergey Levine and Karol Hausman and Brian Ichter},
  title = {{Inner Monologue: Embodied Reasoning through Planning with Language Models}},
  journal = {arXiv preprint arXiv:2207.05608},
  year = {2022},
  url = {https://arxiv.org/abs/2207.05608}
}

@article{palme,
  author = {Danny Driess and Fei Xia and Mehdi S. M. Sajjadi and Corey Lynch and Aakanksha Chowdhery and Brian Ichter and Ayzaan Wahid and Jonathan Tompson and Quan Vuong and Tianhe Yu and Wenlong Huang and Yevgen Chebotar and Pierre Sermanet and Daniel Duckworth and Sergey Levine and Vincent Vanhoucke and Karol Hausman and Marc Toussaint and Klaus Greff and Andy Zeng and Igor Mordatch and Pete Florence},
  title = {{PaLM-E: An Embodied Multimodal Language Model}},
  journal = {arXiv preprint arXiv:2303.03378},
  year = {2023},
  url = {https://arxiv.org/abs/2303.03378}
}

@article{progprompt,
  author = {Ishika Singh and Valts Blukis and Arsalan Mousavian and Ankit Goyal and Danfei Xu and Jonathan Tremblay and Dieter Fox and Jesse Thomason and Animesh Garg},
  title = {{ProgPrompt: Generating Situated Robot Task Plans using Large Language Models}},
  journal = {arXiv preprint arXiv:2209.11302},
  year = {2022},
  url = {https://arxiv.org/abs/2209.11302}
}

@article{socratic,
  author = {Andy Zeng and Maria Attarian and Brian Ichter and Krzysztof Choromanski and Adrian Wong and Stefan Welker and Federico Tombari and Aveek Purohit and Michael Ryoo and Vikas Sindhwani and Johnny Lee and Vincent Vanhoucke and Pete Florence},
  title = {{Socratic Models: Composing Zero-Shot Multimodal Reasoning with Language}},
  journal = {arXiv preprint arXiv:2204.00598},
  year = {2022},
  url = {https://arxiv.org/abs/2204.00598}
}

@article{rekep,
  author = {Wenlong Huang and Chen Wang and Yunzhu Li and Ruohan Zhang and Li Fei-Fei},
  title = {{ReKep: Spatio-Temporal Reasoning of Relational Keypoint Constraints for Robotic Manipulation}},
  journal = {arXiv preprint arXiv:2409.01652},
  year = {2024},
  url = {https://arxiv.org/abs/2409.01652}
}

@article{rth,
  author = {Suneel Belkhale and Tianli Ding and Ted Xiao and Pierre Sermanet and Quon Vuong and Jonathan Tompson and Yevgen Chebotar and Debidatta Dwibedi and Dorsa Sadigh},
  title = {{RT-H: Action Hierarchies Using Language}},
  journal = {arXiv preprint arXiv:2403.01823},
  year = {2024},
  url = {https://arxiv.org/abs/2403.01823}
}

@article{okrobot,
  author = {Peiqi Liu and Yaswanth Orru and Jay Vakil and Chris Paxton and Nur Muhammad Mahi Shafiullah and Lerrel Pinto},
  title = {{OK-Robot: What Really Matters in Integrating Open-Knowledge Models for Robotics}},
  journal = {arXiv preprint arXiv:2401.12202},
  year = {2024},
  url = {https://arxiv.org/abs/2401.12202}
}

@article{teachingfeel2020,
  author = {Matthew Purri and Kristin Dana},
  title = {{Teaching Cameras to Feel: Estimating Tactile Physical Properties of Surfaces From Images}},
  journal = {arXiv preprint arXiv:2004.14487},
  year = {2020},
  url = {https://arxiv.org/abs/2004.14487}
}

@article{lookfeel2017,
  author = {Wenzhen Yuan and Shaoxiong Wang and Siyuan Dong and Edward Adelson},
  title = {{Connecting Look and Feel: Associating the visual and tactile properties of physical materials}},
  journal = {arXiv preprint arXiv:1704.03822},
  year = {2017},
  url = {https://arxiv.org/abs/1704.03822}
}

@article{omnipush2019,
  author = {Maria Bauza and Ferran Alet and Yen-Chen Lin and Tomas Lozano-Perez and Leslie P. Kaelbling and Phillip Isola and Alberto Rodriguez},
  title = {{Omnipush: accurate, diverse, real-world dataset of pushing dynamics with RGB-D video}},
  journal = {arXiv preprint arXiv:1910.00618},
  year = {2019},
  url = {https://arxiv.org/abs/1910.00618}
}

@article{tactilevlm2025,
  author = {Zexiang Guo and Hengxiang Chen and Xinheng Mai and Qiusang Qiu and Gan Ma and Zhanat Kappassov and Qiang Li and Nutan Chen},
  title = {{Robotic Perception with a Large Tactile-Vision-Language Model for Physical Property Inference}},
  journal = {arXiv preprint arXiv:2506.19303},
  year = {2025},
  url = {https://arxiv.org/abs/2506.19303}
}

@inproceedings{galileo2015,
  author = {Jiajun Wu and Ilker Yildirim and Joseph J. Lim and William T. Freeman and Joshua B. Tenenbaum},
  title = {{Galileo}: Perceiving Physical Object Properties by Integrating a Physics Engine with Deep Learning},
  booktitle = {Advances in Neural Information Processing Systems},
  volume = {28},
  year = {2015},
  url = {https://papers.neurips.cc/paper_files/paper/2015/hash/d09bf41544a3365a46c9077ebb5e35c3-Abstract.html}
}

@inproceedings{image2mass2017,
  author = {Trevor Standley and Ozan Sener and Dawn Chen and Silvio Savarese},
  title = {{image2mass}: Estimating the Mass of an Object from Its Image},
  booktitle = {Proceedings of the 1st Annual Conference on Robot Learning},
  series = {Proceedings of Machine Learning Research},
  volume = {78},
  pages = {324--333},
  year = {2017},
  url = {https://proceedings.mlr.press/v78/standley17a.html}
}

@article{tactileglove2019,
  author = {Subramanian Sundaram and Petr Kellnhofer and Yunzhu Li and Jun-Yan Zhu and Antonio Torralba and Wojciech Matusik},
  title = {Learning the signatures of the human grasp using a scalable tactile glove},
  journal = {Nature},
  volume = {569},
  pages = {698--702},
  year = {2019},
  doi = {10.1038/s41586-019-1234-z},
  url = {https://www.nature.com/articles/s41586-019-1234-z}
}

@inproceedings{metaworld2020,
  title={Meta-World: A Benchmark and Evaluation for Multi-Task and Meta Reinforcement Learning},
  author={Yu, Tianhe and Quillen, Deirdre and He, Zhanpeng and Julian, Ryan and Hausman, Karol and Finn, Chelsea and Levine, Sergey},
  booktitle={Conference on Robot Learning (CoRL)},
  pages={1094--1100},
  year={2020}
}

@article{rlbench2020,
  title={RLBench: The Robot Learning Benchmark \& Learning Environment},
  author={James, Stephen and Ma, Zicong and Arrojo, David Rovick and Davison, Andrew J.},
  journal={IEEE Robotics and Automation Letters},
  volume={5},
  number={2},
  pages={3019--3026},
  year={2020}
}

@article{robosuite2020,
  title={robosuite: A Modular Simulation Framework and Benchmark for Robot Learning},
  author={Zhu, Yuke and Wong, Josiah and Mandlekar, Ajay and Mart{\'i}n-Mart{\'i}n, Roberto and Joshi, Abhishek and Lin, Kevin and Maddukuri, Abhiram and Nasiriany, Soroush and Zhu, Yifeng},
  journal={arXiv preprint arXiv:2009.12293},
  year={2020}
}

@article{calvin2022,
  title={CALVIN: A Benchmark for Language-Conditioned Policy Learning for Long-Horizon Robot Manipulation Tasks},
  author={Mees, Oier and Hermann, Lukas and Rosete-Beas, Erick and Burgard, Wolfram},
  journal={IEEE Robotics and Automation Letters},
  volume={7},
  number={3},
  pages={7327--7334},
  year={2022}
}

@inproceedings{maniskill2,
  title={ManiSkill2: A Unified Benchmark for Generalizable Manipulation Skills},
  author={Gu, Jiayuan and Xiang, Fanbo and Li, Xuanlin and Ling, Zhan and Liu, Xiqiang and Mu, Tongzhou and Tang, Yihe and Tao, Stone and Wei, Xinyue and Yao, Yunchao and Yuan, Xiaodi and Xie, Pengwei and Huang, Zhiao and Chen, Rui and Su, Hao},
  booktitle={International Conference on Learning Representations (ICLR)},
  year={2023},
  url={https://arxiv.org/abs/2302.04659}
}

@inproceedings{arnold2023,
  title={ARNOLD: A Benchmark for Language-Grounded Task Learning With Continuous States in Realistic 3D Scenes},
  author={Gong, Ran and Huang, Jiangyong and Zhao, Yizhou and Geng, Haoran and Gao, Xiaofeng and Wu, Qingyang and Ai, Wensi and Zhou, Ziheng and Terzopoulos, Demetri and Zhu, Song-Chun and Jia, Baoxiong and Huang, Siyuan},
  booktitle={Proceedings of the IEEE/CVF International Conference on Computer Vision (ICCV)},
  pages={20483--20495},
  year={2023}
}

@inproceedings{colosseum2024,
  title={THE COLOSSEUM: A Benchmark for Evaluating Generalization for Robotic Manipulation},
  author={Pumacay, Wilbert and Singh, Ishika and Duan, Jiafei and Krishna, Ranjay and Thomason, Jesse and Fox, Dieter},
  booktitle={Robotics: Science and Systems (RSS)},
  year={2024}
}

@inproceedings{farneback2003,
  author    = {Farneb{\"a}ck, Gunnar},
  title     = {Two-Frame Motion Estimation Based on Polynomial Expansion},
  booktitle = {Scandinavian Conference on Image Analysis},
  pages     = {363--370},
  year      = {2003},
  doi       = {10.1007/3-540-45103-X_50}
}

@article{tacinno,
  author = {Weile Li and Yunfan Lou and Muqing Shi and Zihao Zhang and Zhenbiao Huang and Boxian Yao and Xiyu Zhu and Zhibo Pang},
  title = {{TacInno}: Teaching {Vision-Language-Action} Models the Contact Dynamics Beyond Vision and Action},
  journal = {arXiv preprint arXiv:2611.26405},
  year = {2026},
  url = {https://arxiv.org/abs/2611.26405}
}

@article{dreamtac,
  author = {Yunfan Lou and Yifan Ye and Yankai Fu and Jun Cen and Xiaowei Chi and Yaoxu Lyu and Peidong Jia and Sirui Han and Zhihe Lu and Shanghang Zhang},
  title = {{Dream-Tac}: A Unified Tactile World Action Model for Contact-Rich Robot Manipulation},
  journal = {arXiv preprint arXiv:2606.08737},
  year = {2026},
  url = {https://arxiv.org/abs/2606.08737}
}
}

\clearpage
\appendix
\setcounter{table}{0}
\setcounter{figure}{0}
\renewcommand{\thetable}{S\arabic{table}}
\renewcommand{\thefigure}{S\arabic{figure}}
\renewcommand{\theHtable}{supp.\arabic{table}}
\renewcommand{\theHfigure}{supp.\arabic{figure}}
\maketitlesupplementary

\begin{figure*}[!b]\centering
\includegraphics[width=.88\linewidth]{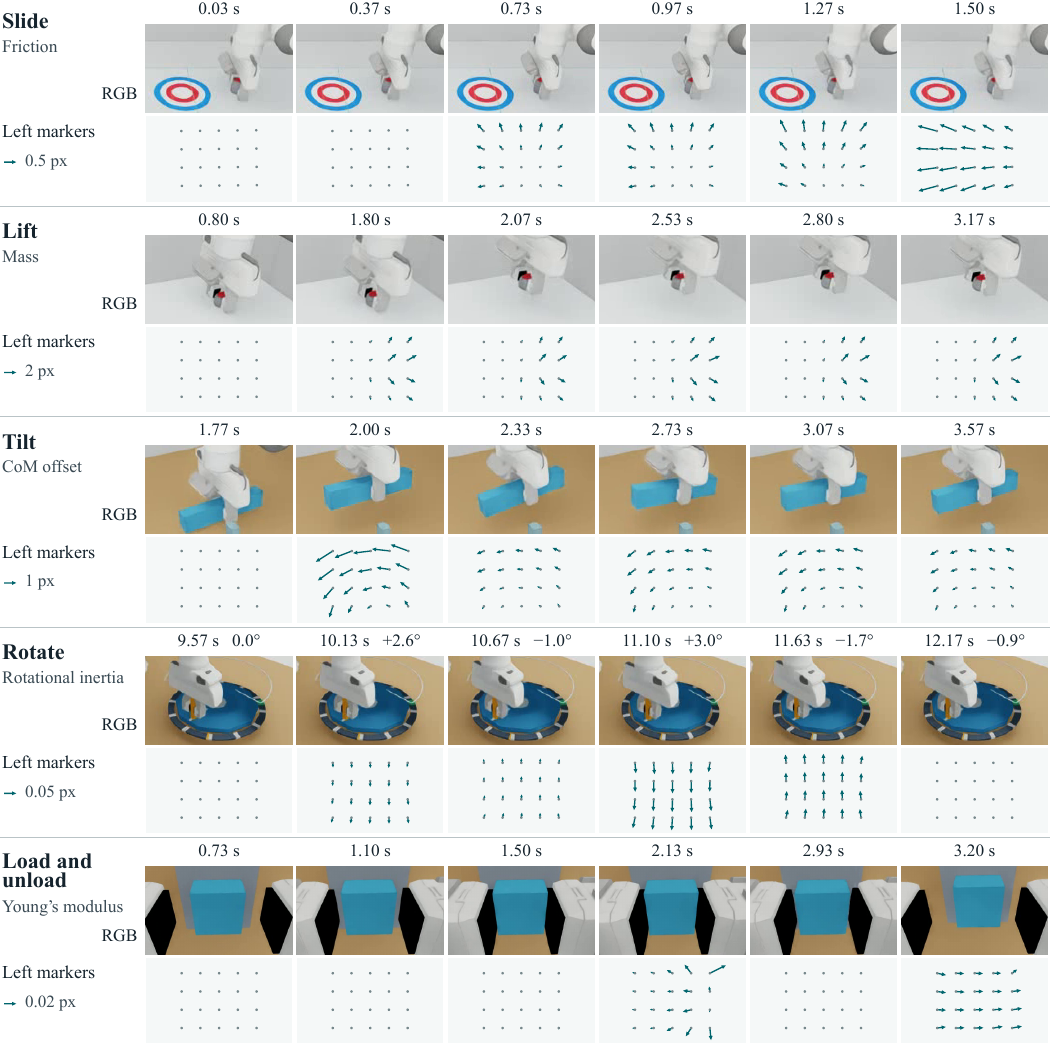}
\caption{Five sensing motions, each shown at six times. RGB is recorded by the external camera for the first four motions and by the wrist camera for loading and unloading. Dots mark the initial displayed positions of 20 left-pad markers. Arrows show their displacement in sensor pixels relative to that first column, with one scale per motion. Signed rotor angles are averaged over each frame interval.}\label{fig:sense}
\end{figure*}

\section{Details of Active Sensing Protocols}

Figure~\ref{fig:sense} shows the five motions used to estimate physical properties before the agent manipulates the same object. The head and wrist cameras record the object's motion. Images and marker displacements from both tactile pads capture changes at the contacts. In the three tasks that require two estimates, Push-or-Lift Transport measures mass followed by track friction, Platform Balancing measures mass followed by center-of-mass (CoM) offset, and In-Hand Pivoting measures contact friction followed by CoM offset. Each property query reads the sequence recorded for its own protocol.

Tables~1--5 and Figs.~1--4 refer to the main paper. Supplementary tables and figures carry an S prefix.

\clearpage

\begin{lrbox}{\columnTableBox}\begin{minipage}{\columnwidth}\centering
\captionof{table}{Settings of the shared global Transformer. Each of the 11 scalar readouts corresponds to one task--property pair.}\label{tab:training}
\small\setlength{\tabcolsep}{2.5pt}
\begin{tabularx}{\linewidth}{@{}L{0.26\linewidth}Y@{}}\toprule
Setting & Value \\\midrule
Image and marker inputs & $128\times128$ images. Five streams encode visual RGB, visual flow, tactile RGB, tactile flow, and marker motion.\\
Encoders & Four ResNet-18 image encoders, initialized from ImageNet. Within each stream, the two sensor sources share weights. A point encoder pools markers with attention.\\
Fusion and readout & Four pre-normalized blocks, 8 attention heads, width 256, feed-forward width 1,024, dropout 0.1. One learned query and scalar head per task--property pair.\\
Training loss & Smooth-L1 with transition at 1 in standardized target space. Take the log of Young's modulus before standardization. Average across properties within each task, then across tasks.\\
Optimizer and schedule & AdamW, $(\beta_1,\beta_2)=(0.9,0.999)$, $\epsilon=10^{-8}$, weight decay $10^{-3}$. Peak rates $10^{-4}$ for the main network and $10^{-5}$ for the backbone. Five warm-up epochs, followed by cosine decay. Gradient clipping at 1.\\
Update and selection & Eight tasks per optimizer update, 150 updates per epoch. Seed 20261028. Global Transformer selected at epoch 93.\\\bottomrule
\end{tabularx}
\end{minipage}\end{lrbox}

\begin{table*}[!b]\centering
\caption{Training and validation frame allocation by task and probe. Each probe uses 24 distinct frames. Tasks with two probes use 48 frames per episode.}\label{tab:sampling}
\small\renewcommand{\arraystretch}{1.02}\setlength{\tabcolsep}{3.5pt}
\begin{tabularx}{\linewidth}{@{}L{0.215\linewidth}L{0.14\linewidth}Y@{}}\toprule
Task & Property & Target frames by stage, in acquisition order \\\midrule
Targeted Sliding & Track friction & Baseline~2, grasp (remainder), all forward and return slide frames, recovery~1.\\
\addlinespace[2pt]
Collision-based Placement & Mass & Settle~1, grasp~1, lift~6, hold~5, raise~5, lower~5, recover~1.\\
\addlinespace[2pt]
Beam Balancing & CoM offset & Ready~1, grasp~1, lift~2, positive pitch~5, negative pitch~10, return to level~4, finish~1.\\
\addlinespace[2pt]
Inertial Reorientation & Rotational inertia & Open baseline~1, then one frame nearest the midpoint of each setup stage (open gripper, approach hover pose, approach handle, calibrate unloaded tool center, move to pre-contact pose), grasp handle~4, turn~12, return toward zero~2.\\
\addlinespace[2pt]
Load Selection & Young's modulus & Unloaded reference~1, zero-load contact~1, first loading ramp~1, hold~6 at each of three load levels, unload~2, recover~1.\\
\midrule
Push-or-Lift Transport & Mass & Settle~1, grasp~1, lift~6, hold~5, raise~5, lower~5, recover~1.\\
 & Track friction & Baseline~2, grasp (remainder), all forward and return slide frames, recovery~1.\\
\addlinespace[2pt]
Platform Balancing & Mass & Settle~1, grasp~1, lift~6, hold~5, raise~5, lower~5, recover~1.\\
 & CoM offset & Ready~1, grasp~1, lift~2, positive pitch~5, negative pitch~10, return to level~4, finish~1.\\
\addlinespace[2pt]
In-Hand Pivoting & Finger friction & Baseline~2, grasp (remainder), all forward and return slide frames, recovery~1.\\
 & CoM offset & Ready~1, grasp~2, lift~3, positive pitch~5, negative pitch~8, return to level~4, finish~1.\\\bottomrule
\end{tabularx}
\end{table*}

\section{Details of Physical Property Estimation}

Table~\ref{tab:training} gives the training settings. Each simulation task contributes 75 physical-parameter configurations with three acquisitions per configuration. We assign 50 configurations to training and 25 to development validation, yielding 150 and 75 episodes per task.

\insertcolumntable

\newpage

Across eight tasks this gives 1,200 training and 600 validation episodes. All repeats, frames and constituent sequences of a configuration follow the same assignment. Normalization uses the training split. We select one joint checkpoint per architecture using the lowest macro-averaged validation Smooth-L1 loss and report its performance on that development split.

All streams share the indices in Table~\ref{tab:sampling} and retain capture times for temporal embeddings and marker velocities. Multi-frame stages use the captures nearest evenly spaced times, including both endpoints. Single-frame stages use the first capture in the initial stage, the midpoint where indicated, and the last capture otherwise. Mass probes fill any shortfall in raising or lowering from hold, lift and recovery, in that order.

For each camera and tactile pad, we resize the selected RGB frames to \(128\times128\), convert them to grayscale and compute forward optical flow between successive frames. Farneb\"ack's method~\cite{farneback2003} fits a quadratic intensity model \(I_j(\mathbf z)\approx\mathbf z^\top A_j\mathbf z+\mathbf b_j^\top\mathbf z+c_j\) in local pixel coordinates \(\mathbf z\). If a patch translates by \(\mathbf d=(u,v)^\top\) from frame \(t-1\) to \(t\), its quadratic term \(A\) is unchanged and the linear terms satisfy
\[
  2A\mathbf d=\mathbf b_{t-1}-\mathbf b_t .
\]
We estimate \(\mathbf d\) by least squares over a \(15\times15\) window, using three pyramid levels (scale \(0.5\)) and three iterations per level. The polynomial expansion uses a neighborhood size of 5 and Gaussian smoothing with \(\sigma=1.2\). We attach the normalized displacement \((u/128,v/128)\) to frame \(t\) and scale both channels by 20 at the encoder input. The first flow field is zero and its tokens are masked.

\onecolumn
\setlength{\multicolsep}{0pt}

\begin{suppcolumns}

\subsection{Details of Error Metrics and Tolerances}

Table~\ref{tab:arch} extends main Table~1 by varying the absolute tolerance while keeping predictions, splits and checkpoints fixed. At a tolerance of 2\% of the property's range, the global Transformer attains 98.00\%. At 1\%, bidirectional Mamba attains the highest accuracy. Accuracy therefore depends on the precision required of the measurement.

\begin{suppdisplay}[7pt]
\captionof{table}{Development validation for eight estimator architectures. NMAE and accuracy are percentages. The tolerance in each accuracy column is relative to the property's full design-domain span.}\label{tab:arch}
\small\renewcommand{\arraystretch}{1.18}\setlength{\tabcolsep}{2.5pt}
\begin{tabularx}{\linewidth}{@{}Yrrrrr@{}}\toprule
Architecture & Epoch & NMAE & \multicolumn{3}{c}{Accuracy (\%)}\\
\cmidrule(l){4-6}
 & & (\%) & @1\% & @2\% & @5\% \\\midrule
Hierarchical Transformer & 130 & 0.63 & 79.50 & 94.75 & 100.00 \\
Late-fusion Transformer & 92 & 0.65 & 81.42 & 95.00 & 99.58 \\
Frame-level BiGRU & 91 & 0.72 & 78.33 & 93.08 & 98.58 \\
Bottleneck Transformer & 93 & 0.58 & 83.17 & 95.17 & 100.00 \\
TCN & 106 & 0.63 & 81.42 & 94.50 & 99.25 \\
Bidirectional Mamba & 128 & 0.53 & 86.42 & 96.75 & 99.42 \\
LMF & 98 & 0.67 & 80.33 & 94.08 & 99.42 \\
\textbf{Global Transformer} & 93 & 0.52 & 84.58 & 98.00 & 100.00 \\
\bottomrule\end{tabularx}
\end{suppdisplay}

\nextsuppcolumn

For acquisition \(r\) in configuration \(c\) of task \(k\) and property \(p\), let \(e_{kcpr}=|\hat\theta_{kcpr}-\theta_{kcp}|\), measured in the units of Table~\ref{tab:units}. Let \(R_{kp}=U_{kp}-L_{kp}\) be the design-domain span. For a given task and property, there are \(C=25\) validation configurations and \(J=3\) acquisitions per configuration. The two per-output metrics are
\begin{align*}
 \mathrm{NMAE}_{kp}&=\frac{100}{CJ}\sum_{c=1}^{C}\sum_{r=1}^{J}\frac{e_{kcpr}}{R_{kp}},\\
 \mathrm{Acc@2\%}_{kp}&=\frac{100}{CJ}\sum_{c=1}^{C}\sum_{r=1}^{J}\mathbf{1}\!\left[e_{kcpr}\leq0.02R_{kp}\right].
\end{align*}
Each acquisition contributes one error and one hit indicator. We average first over acquisitions for each property, then over properties within each task, and finally over the eight tasks. In a two-property task, each property thus receives half the task's weight.

Table~\ref{tab:units} reports all 11 outputs. Together they yield a task-macro NMAE of 0.52\% and Acc@2\% of 98.00\%. Track friction in Push-or-Lift Transport and finger friction in In-Hand Pivoting refer to different contact surfaces. For Push-or-Lift Transport, the track-friction range spans the design domain across all admissible masses. With mass \(m\) in kg, \(m\mu\leq0.08\), so the upper friction bound is \(0.08/0.15\approx0.5333\) at the minimum mass.

\end{suppcolumns}

\begin{suppdisplay}
\captionof{table}{Errors of the global Transformer for every task--property output. Domain endpoints, tolerances and MAE use the unit in the property column. Friction coefficients are dimensionless.}\label{tab:units}
\normalsize\renewcommand{\arraystretch}{1.2}\setlength{\tabcolsep}{4pt}
\begin{tabularx}{\linewidth}{@{}Y l r r r r@{}}\toprule
Task & Property & Domain & 2\% tol. & MAE & Hit (\%)\\\midrule
Targeted Sliding & Track friction ($\mu$) & 0.03--0.15 & 0.0024 & 0.000676 & 100.00 \\
Collision-based Placement & Mass (g) & 80--260 & 3.6 & 0.423 & 100.00 \\
Beam Balancing & CoM offset (mm) & $-40$ to 40 & 1.6 & 0.241 & 98.67 \\
Inertial Reorientation & Inertia ($10^{-6}$ kg\,m$^2$) & 1619.27--9795.27 & 163.52 & 40.14 & 100.00 \\
Load Selection & Young's modulus (kPa) & 11.25--85.9375 & 1.4938 & 0.303 & 100.00 \\
Push-or-Lift Transport & Mass (g) & 150--350 & 4 & 0.953 & 100.00 \\
 & Track friction ($\mu$) & 0.15--0.5333 & 0.0076667 & 0.003716 & 88.00 \\
Platform Balancing & Mass (g) & 200--400 & 4 & 1.706 & 89.33 \\
 & CoM offset (mm) & $-20$ to 20 & 0.8 & 0.239 & 98.67 \\
In-Hand Pivoting & Finger friction ($\mu$) & 0.30--0.70 & 0.008 & 0.002641 & 98.67 \\
 & CoM offset (mm) & $-15$ to 15 & 0.6 & 0.218 & 96.00 \\
\bottomrule\end{tabularx}
\end{suppdisplay}

\begin{suppcolumns}

With 75 validation acquisitions per task--property pair, each miss reduces that output's hit rate by \(100/75\) percentage points. For Push-or-Lift Transport, all 75 mass estimates and 66 of 75 track-friction estimates meet their respective tolerances.

\nextsuppcolumn

Averaging the two hit rates gives \(94.00\%\) for Push-or-Lift Transport. The same calculation gives \(94.00\%\) for Platform Balancing and \(97.33\%\) for In-Hand Pivoting. These three task scores each carry the same weight as a single-property task in the macro average.

\end{suppcolumns}

\clearpage

\begin{suppcolumns}

For Young's modulus, we invert the training transform before computing errors in kPa. All three material bands share the full-span tolerance of 1.49375\,kPa in the main comparison, and all validation acquisitions meet it. Table~\ref{tab:bands} also reports accuracy at 2\% of each band's own width to quantify resolution within a band.

\begin{suppdisplay}[7pt]
\captionof{table}{Load Selection on the same validation predictions, using a separate tolerance for each modulus band. Each configuration contributes three acquisitions.}\label{tab:bands}
\small\renewcommand{\arraystretch}{1.18}\setlength{\tabcolsep}{2.5pt}
\begin{tabularx}{\linewidth}{@{}Y rrrr@{}}\toprule
Band (kPa) & Groups & \shortstack{Tolerance\\(kPa)} & \shortstack{MAE\\(kPa)} & Hit (\%)\\\midrule
11.25--13.75 & 9 & 0.0500 & 0.127 & 7.41\\
28.125--34.375 & 8 & 0.1250 & 0.500 & 20.83\\
70.3125--85.9375 & 8 & 0.3125 & 0.305 & 54.17\\\bottomrule
\end{tabularx}
\end{suppdisplay}

\nextsuppcolumn

\subsection{Details of Architecture Comparisons}

Table~\ref{tab:archunits} breaks down main Table~1 by task and property, using one checkpoint per architecture. The global Transformer has the lowest task-macro NMAE. The upper panel gives one MAE for each of the five single-property tasks. In the lower panel, adjacent columns give the two errors for the same task. Each entry averages 75 acquisition errors in the target's physical unit. The two entries for Push-or-Lift Transport, for example, use grams for mass and a dimensionless coefficient for track friction.

\end{suppcolumns}

\begin{suppdisplay}
\captionof{table}{MAE on the same development validation configurations for every architecture. Inertia uses units of $10^{-6}$\,kg\,m$^2$. The two friction coefficients in the lower panel refer to the track and finger contacts respectively.}\label{tab:archunits}
\normalsize\renewcommand{\arraystretch}{1.23}\setlength{\tabcolsep}{4pt}
\begin{tabularx}{\linewidth}{@{}Yrrrrr@{}}\toprule
\multicolumn{6}{@{}l}{\textit{Single-property tasks, in main Fig.~3 order}}\\
Architecture & Friction & Mass (g) & CoM (mm) & Inertia & Modulus (kPa)\\\midrule
Hierarchical Transformer & 0.000835 & 0.477 & 0.276 & 67.63 & 0.271\\
Late-fusion Transformer & 0.000685 & 0.482 & 0.336 & 65.92 & 0.231\\
Frame-level BiGRU & 0.000836 & 0.344 & 0.296 & 35.75 & 0.313\\
Bottleneck Transformer & 0.000825 & 0.467 & 0.274 & 76.17 & 0.190\\
TCN & 0.000586 & 0.327 & 0.282 & 45.53 & 0.266\\
Bidirectional Mamba & 0.000460 & 0.241 & 0.280 & 41.21 & 0.200\\
LMF & 0.000750 & 0.418 & 0.344 & 49.18 & 0.320\\
\textbf{Global Transformer} & 0.000676 & 0.423 & 0.241 & 40.14 & 0.303\\
\bottomrule\end{tabularx}
\par\medskip
\begin{tabularx}{\linewidth}{@{}Yrrrrrr@{}}\toprule
& \multicolumn{2}{c}{Push-or-Lift Transport} & \multicolumn{2}{c}{Platform Balancing} & \multicolumn{2}{c}{In-Hand Pivoting}\\
\cmidrule(lr){2-3}\cmidrule(lr){4-5}\cmidrule(l){6-7}
Architecture & Mass (g) & Friction & Mass (g) & CoM (mm) & Friction & CoM (mm)\\\midrule
Hierarchical Transformer & 1.714 & 0.003884 & 2.540 & 0.243 & 0.002593 & 0.205\\
Late-fusion Transformer & 1.318 & 0.002863 & 2.473 & 0.414 & 0.003480 & 0.329\\
Frame-level BiGRU & 2.005 & 0.010100 & 2.455 & 0.274 & 0.003745 & 0.262\\
Bottleneck Transformer & 1.413 & 0.003118 & 1.862 & 0.270 & 0.002103 & 0.203\\
TCN & 1.704 & 0.004122 & 2.919 & 0.498 & 0.002710 & 0.247\\
Bidirectional Mamba & 1.055 & 0.003306 & 3.038 & 0.331 & 0.003037 & 0.229\\
LMF & 1.770 & 0.003402 & 2.479 & 0.413 & 0.003886 & 0.311\\
\textbf{Global Transformer} & 0.953 & 0.003716 & 1.706 & 0.239 & 0.002641 & 0.218\\
\bottomrule\end{tabularx}
\end{suppdisplay}

\begin{suppcolumns}

The frame-level BiGRU has the smallest inertia MAE, \(35.75\times10^{-6}\,\mathrm{kg\,m^2}\), while bidirectional Mamba has the smallest collision-projectile mass MAE, \(0.241\,\mathrm{g}\).

\nextsuppcolumn

For Push-or-Lift Transport, the global Transformer has the lowest mass MAE (\(0.953\,\mathrm{g}\)), while late fusion has the lowest track-friction MAE (\(0.002863\)). The ranking can thus change between the two measurements made in one task.

\end{suppcolumns}

\clearpage

\begin{suppcolumns}

\section{Details of the PhysGuide Agent Harness}

In the main paper's full PhysGuide evaluation, the harness passes the frozen global Transformer's estimate to the agent. The probe and subsequent manipulation take place in the same scene. The agent can send up to two ordered primitives in an \texttt{act\_chunk} call tied to its current observation. The executor reports which primitives ran and returns fresh images and robot measurements. If it returns after the first primitive, the agent can use that feedback to decide whether to issue the second one.

\nextsuppcolumn

In Figure~\ref{fig:harness}, the estimated track friction is 0.0319. The agent requests acceleration followed by jaw unloading. The measured tool center point (TCP) speed reaches 0.253\,m/s, but the force ramp was skipped. The agent issues the ramp alone. Residual pad deformation prompts a further 0.05\,s at zero commanded force before it opens the jaws. It then stops the arm in a separate call and waits for the slider to settle. At termination the scorer recorded a target error of \(7.6\,\mathrm{mm}\), zero slider speed and \(0.26\,\mathrm{s}\) of stability.

\end{suppcolumns}

\begin{suppdisplay}
\includegraphics[width=1.0\linewidth]{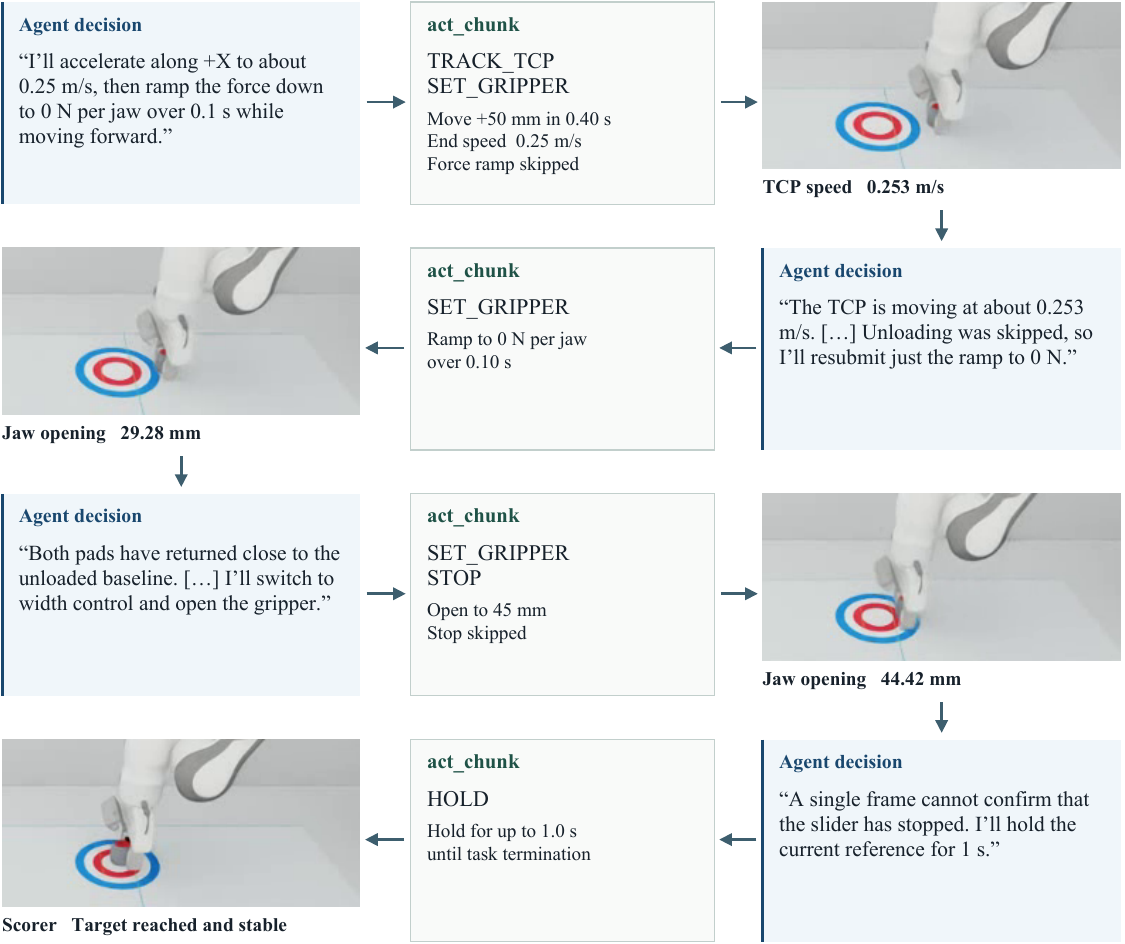}
\captionof{figure}{Four decisions in a Targeted Sliding development episode illustrate how the harness returns feedback to the agent. Follow the arrows from the upper left. Each row pairs a translated excerpt from the agent's public decision log with its requested action chunk and the latest third-person frame at or before the chunk returned. Labels beneath the frames come from robot feedback or the terminal scorer.}\label{fig:harness}
\end{suppdisplay}

\clearpage

\begin{suppcolumns}

\section{Details of PhysVarBench Tasks}

For the tasks in Figure~\ref{fig:taskgoals}, demonstrations align images and proprioception at robot tick \(k\). Each 30\,Hz image precedes four 120\,Hz control ticks. Seven tasks store one expert command for \((k,k+4]\), and Inertial Reorientation stores all four native commands. Training masks unused action fields and padding past the episode end.

\nextsuppcolumn

All four learned baselines receive the task instruction. \(\pi_{0.5}\) uses camera images and robot state, with unavailable views masked. Fast-WAM combines the head and wrist views and conditions on proprioception. N0-VTLA also reads bilateral tactile images with a reference for each pad. N0-TWAM conditions on RGB and tactile images, including tactile changes from the first frame. Its adapter handles robot state outside the model. Table~\ref{tab:priors} summarizes the physical relations PhysGuide can derive from the supplied task priors.

\end{suppcolumns}

\begin{suppdisplay}
\includegraphics[width=1.0\linewidth]{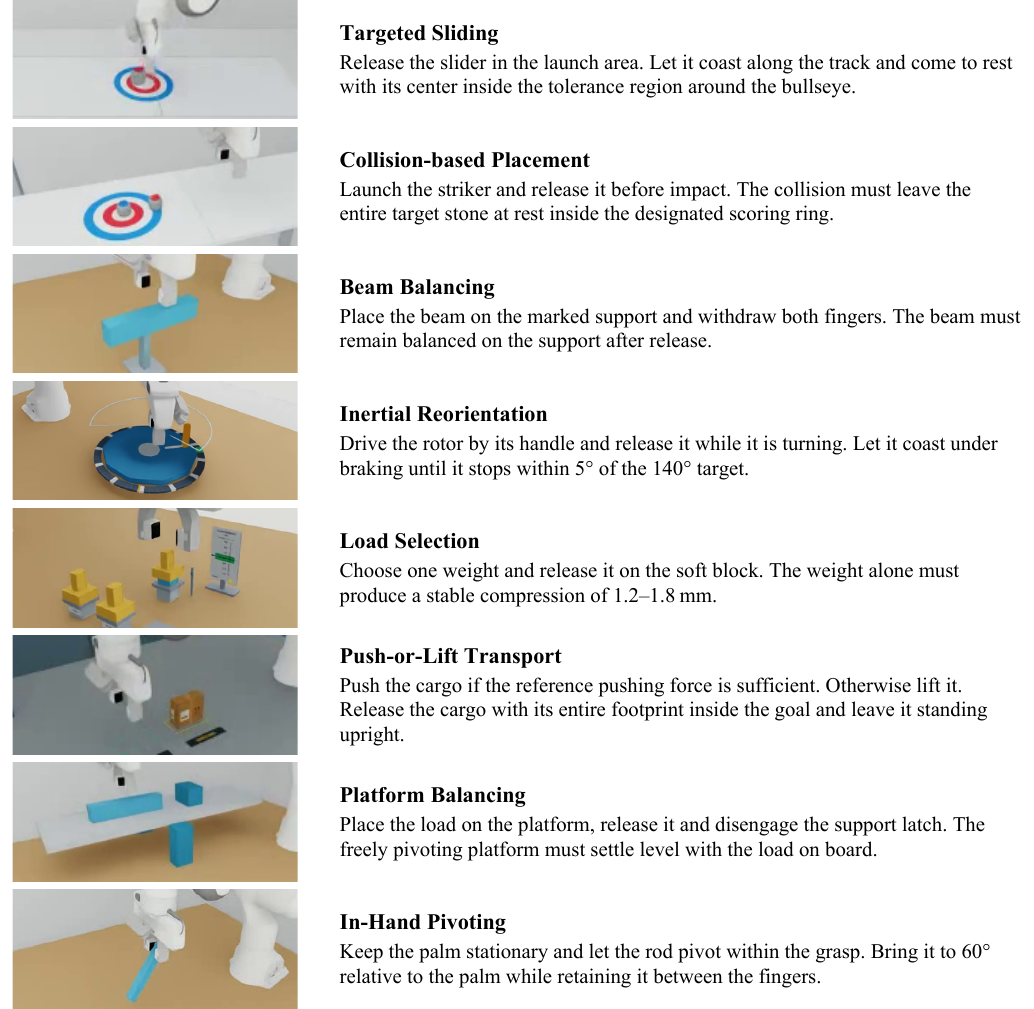}
\captionof{figure}{PhysVarBench manipulation goals, in the order of main Fig.~3. Each image is a third-person frame from the end of a successful simulation rollout. The text summarizes the goal across physical configurations.}\label{fig:taskgoals}
\end{suppdisplay}

\clearpage

\begin{suppdisplay}
\captionof{table}{Physical priors and their task-specific implications for the eight simulation tasks. A hat denotes an estimated property.}\label{tab:priors}
\small\renewcommand{\arraystretch}{1.15}\setlength{\tabcolsep}{4pt}
\begin{tabularx}{\linewidth}{@{}L{.21\linewidth}L{.43\linewidth}Y@{}}\toprule
Task & Physical relation & Conditions and notation \\\midrule
Targeted Sliding &
  \(v_{\rm release}^2 \simeq 2\hat\mu g s\) &
  \(s\) is the horizontal stopping distance after release.\\
Collision-based Placement &
  \(v_2^+ = (1+e)\hat m v_1^-/(\hat m+m_2)\) \newline
  \(v_{\rm out}^2 = v_{\rm in}^2-2\mu g\ell\) &
  Head-on impact with a stationary target of mass \(m_2\) and restitution \(e\). Each track segment has length \(\ell\) and friction \(\mu\).\\
Beam Balancing &
  \(x_{\rm support}=x_{\rm ref}+\widehat{\Delta x}\) &
  \(\widehat{\Delta x}\) is the signed CoM offset from the beam reference point.\\
Inertial Reorientation &
  \(\hat I\dot\omega=\tau_{\rm hand}-\tau_b\tanh(\omega/\omega_\epsilon)\) &
  Brake torque \(\tau_b\), speed scale \(\omega_\epsilon\). After release, \(\tau_{\rm hand}=0\).\\
Load Selection &
  \(M_{\rm load}g/A \simeq \hat E\,\delta/L\) &
  Small uniaxial compression \(\delta\) of a block of area \(A\) and initial height \(L\).\\
Push-or-Lift Transport &
  \(\hat\mu_{\rm track}\hat m g\le 2\mu_{\rm finger}N_{\rm push}\) (push) \newline
  \(\hat m g\le 2\mu_{\rm finger}N_{\rm lift}\) (lift) &
  \(N\) is the per-jaw reference normal force. Push when both modes are feasible.\\
Platform Balancing &
  \(Q_0+\hat m(x_{\rm ref}+\widehat{\Delta x})=0\) &
  \(Q_0\) is the unloaded platform's signed first mass moment. The pivot is the origin at level.\\
In-Hand Pivoting &
  \(I_O\dot\omega=\tau_g+\tau_c,\quad
    \tau_g=(\vec r_{\rm CoM}\times m\vec g)\cdot\vec e_O\) \newline
  \(\lvert\tau_c\rvert\le\hat\mu(N_Lr_L+N_Rr_R)\) &
  \(\vec e_O\) is the grasp-axis unit vector. The CoM sets the lever arm. The pure-torsion bound uses effective pad radii \(r_L,r_R\).\\
\bottomrule\end{tabularx}
\end{suppdisplay}
\addvspace{\dbltextfloatsep}

\begin{suppcolumns}

\section{Details of Baseline and Ablation Results}

Table~\ref{tab:taskablations} reports the success rate of each policy on each task. During training, each baseline receives a prompt with the name, ground-truth value and unit of each relevant property. At evaluation, the frozen estimator supplies the value in the same prompt.

\nextsuppcolumn

The final three columns each remove one PhysGuide input. Removing the estimator withholds the numerical readout after the probe. Removing formula hints withholds the supplied physical equations and derivation hints. Removing camera calibration withholds the camera metadata while retaining images and cached property estimates.

\end{suppcolumns}

\begin{suppdisplay}
\captionof{table}{Simulation success rates (\%) for the property-conditioned baselines in main Table~3 and the PhysGuide ablations in main Table~4. The final row gives the published eight-task means.}\label{tab:taskablations}
\small\renewcommand{\arraystretch}{1.22}\setlength{\tabcolsep}{3.5pt}
\begin{tabular*}{\linewidth}{@{}l@{\extracolsep{\fill}}cccccccc@{}}\toprule
 & \multicolumn{4}{c}{Property-conditioned baselines} & \multicolumn{4}{c}{PhysGuide}\\
\cmidrule(lr){2-5}\cmidrule(l){6-9}
Task & \(\pi_{0.5}\) & N0-VTLA & Fast-WAM & N0-TWAM & Full &
  \shortstack{w/o\\estimator} & \shortstack{w/o formula\\hints} & \shortstack{w/o camera\\calibration}\\\midrule
Targeted Sliding         & 34 & 35 & 11 & 30 & 100 & 33 & 100 & 84\\
Collision-based Placement & 11 & 22 & 14 & 21 & 85 & 16 & 49 & 10\\
Beam Balancing           & 16 & 33 & 9 & 23 & 98 & 12 & 81 & 15\\
Inertial Reorientation   & 6 & 12 & 3 & 17 & 43 & 21 & 30 & 5\\
Load Selection           & 18 & 24 & 7 & 17 & 56 & 22 & 64 & 4\\
Push-or-Lift Transport   & 10 & 24 & 8 & 13 & 59 & 44 & 59 & 46\\
Platform Balancing       & 25 & 27 & 15 & 22 & 63 & 13 & 68 & 20\\
In-Hand Pivoting         & 9 & 14 & 2 & 11 & 40 & 27 & 8 & 15\\\midrule
Macro mean               & 16.13 & 23.88 & 8.63 & 19.25 & 68.00 & 23.50 & 57.38 & 24.88\\
\bottomrule\end{tabular*}
\end{suppdisplay}

\begin{suppcolumns}

With the same estimated properties, N0-VTLA reaches 35\% on Targeted Sliding and 33\% on Beam Balancing, compared with 100\% and 98\% for full PhysGuide (Table~\ref{tab:taskablations}).

\nextsuppcolumn

On In-Hand Pivoting the gap narrows to 26 percentage points. N0-VTLA succeeds in 14\% of trials and PhysGuide in 40\%.

\end{suppcolumns}

\clearpage

\begin{suppcolumns}

\section{Details of Real-World Trials}

In Figure~\ref{fig:real}, the turntable continues to rotate after the gripper releases the handle. Its resting orientation is the relevant outcome. For Beam Balancing, the gripper brings the beam over the support and withdraws. The last frame shows whether the support alone carries the beam.

\nextsuppcolumn

In Counterweight Selection, the robot transfers a counterweight to balance the bottle on the opposite side of the scale. In Platform Balancing, the robot adjusts where it places the beam on the platform. The final frames show the balance after the transfer and the tilt of the loaded platform after release.

\end{suppcolumns}

\begin{suppdisplay}
\includegraphics[width=.945\linewidth]{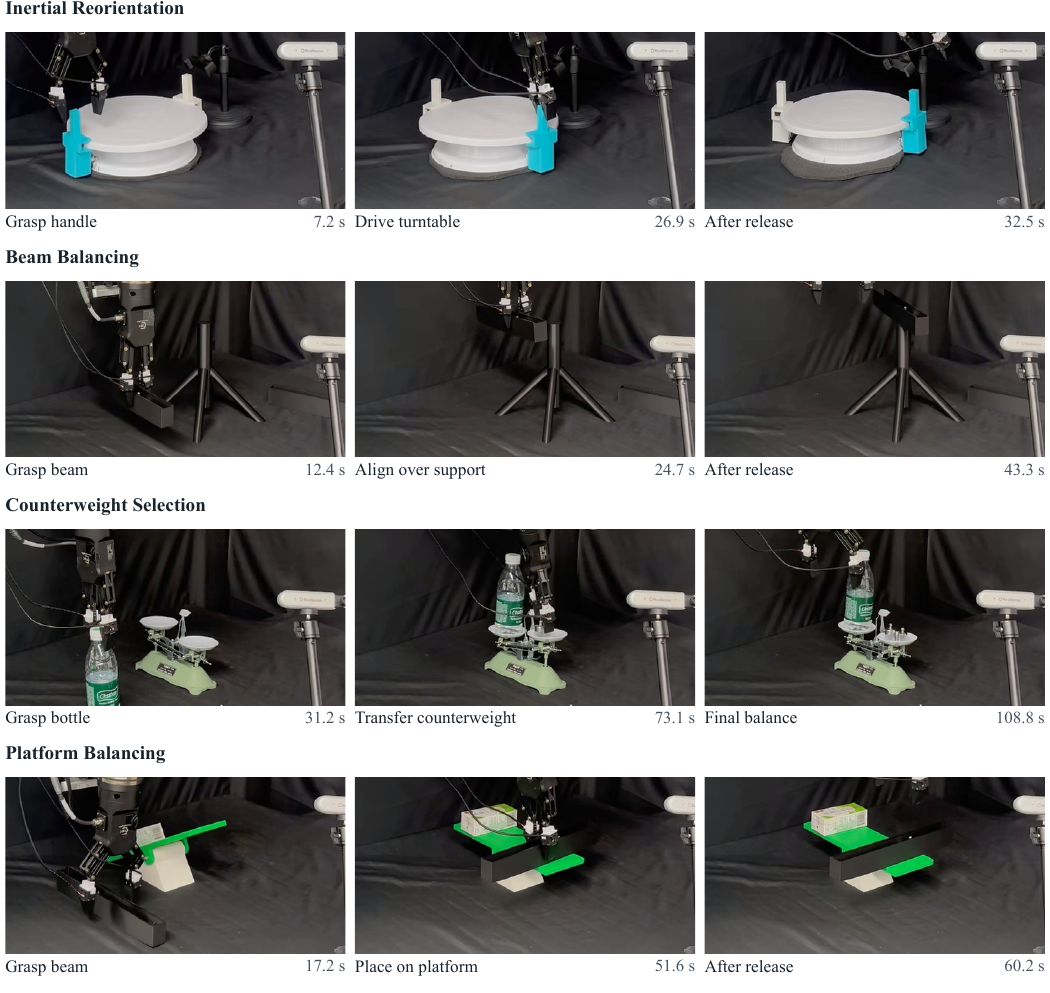}
\captionof{figure}{Three frames from one hardware trial per task, ordered from grasp to final state. Timestamps are relative to the start of each recording.}\label{fig:real}
\end{suppdisplay}

\end{document}